\IfFileExists{latexml.sty}{\RequirePackage{latexml}}{\let\iflatexml\iffalse}
\iflatexml
\documentclass[10pt,letterpaper,onecolumn]{article}
\else
\documentclass[10pt,letterpaper,onecolumn]{fairmeta}
\fi
\newcommand{\NolaDisclosure}{The core image and video experiments were conducted at Meta Superintelligence Labs.
  Shilong, acting in a personal capacity and independently of Meta while affiliated with
  The University of Hong Kong, evaluated additional VAEs, including the MiniMax-H3 image and video VAEs, the HunyuanVideo 1.5 VAE,
  and KVAE-3D, and conducted the face and hand experiments and demonstrations.}
\newcommand{\NolaAbstract}{%
The variational autoencoder (VAE), a core component of latent diffusion models, is widely believed to suffer
from a reconstruction--diffusability dilemma.
Recent work has shown that aligning its clean latents with pretrained representations mitigates this tension.
We further argue that improving the representations of noisy latents is the key to pushing the
reconstruction--diffusability frontier.
Guided by this insight, we design
noisy semantic learning, which uses a semantic denoiser to align noisy latents with pretrained representations.
We identify and overcome four obstacles (information hacking, high-noise bias, clean-target confusion, and
channel imbalance), unlocking its potential to shift the trade-off.
{\color{black}Moreover, we establish a principle for choosing and even combining representation targets: a target
that excels at an understanding task (e.g., text, motion, faces, or hands) helps improve the corresponding diffusability.}
With these designs, our \textbf{NoLA} (\textbf{No}isy \textbf{L}atent \textbf{A}lignment) VAEs substantially raise the reconstruction--diffusability upper bound for both images
and videos against community-released VAEs.
The approach also extends naturally to other modalities such as speech.
}
\iflatexml
\usepackage{iftex,graphicx,amsmath,amssymb,booktabs,array}
\usepackage[table]{xcolor}
\usepackage[numbers,sort&compress]{natbib}
\usepackage{hyperref}
\usepackage[capitalize,nameinlink]{cleveref}
\newcommand{\method}{NoLA-VAE}
\newcommand{\oursrow}{\rowcolor{oursrow}}
\newcommand{\grouphead}[1]{#1}
\newcommand{\mup}{$\uparrow$}
\newcommand{\mdown}{$\downarrow$}
\newcommand{\cmark}{$\checkmark$}
\newcommand{\xmark}{$\times$}
\newcommand{\citedpage}[1]{#1}
\makeatletter
\DeclareRobustCommand{\supp}{Supp\@ifnextchar.{}{.\@}}
\makeatother
\definecolor{paperink}{HTML}{142C40}
\definecolor{paperblue}{HTML}{075EAA}
\definecolor{paperrule}{HTML}{627D90}
\definecolor{paperline}{HTML}{C5D4DF}
\definecolor{paperstripe}{HTML}{F4F7FA}
\definecolor{oursrow}{HTML}{E4EFF9}
\definecolor{citecolor}{HTML}{0865A9}
\definecolor{metabg}{HTML}{F0F5F9}
\crefname{section}{Sec.}{Secs.}
\Crefname{section}{Section}{Sections}
\crefname{table}{Tab.}{Tabs.}
\Crefname{table}{Table}{Tables}
\title{Noisy Latent Semantics Matter: Pushing the Reconstruction--Diffusability Frontier of VAEs for Multimodal Synthesis}
\author{\href{https://openreview.net/profile?id=~Shilong_Zhang1}{Shilong~Zhang}\textsuperscript{1,3}\thanks{\NolaDisclosure},
\href{https://openreview.net/profile?id=~Shoufa_Chen1}{Shoufa~Chen}\textsuperscript{2},
\href{https://openreview.net/profile?id=~Yatai_Ji1}{Yatai~Ji}\textsuperscript{1,2},
\href{https://openreview.net/profile?id=~Hui_Ding1}{Hui~Ding}\textsuperscript{3}\thanks{Project lead.},
\href{https://openreview.net/profile?id=~Wei_Peng4}{Wei~Peng}\textsuperscript{2},
\href{https://openreview.net/profile?id=~Fanny_Yang4}{Fanny~Yang}\textsuperscript{2},
\href{https://openreview.net/profile?id=~Lu_Guo6}{Lu~Guo}\textsuperscript{2},
\href{https://openreview.net/profile?id=~Mindi_Yuan1}{Mindi~Yuan}\textsuperscript{2},
\href{https://openreview.net/profile?id=~Wei_Liu1}{Wei~Liu}\textsuperscript{2},
\href{https://openreview.net/profile?id=~Ping_Luo2}{Ping~Luo}\textsuperscript{1}\\
\textsuperscript{1}The University of Hong Kong, \textsuperscript{2}Meta AI, \textsuperscript{3}Meta Superintelligence Labs}
\date{}

\else
\newif\ifuseoptimistic
\ifXeTeX
  \IfFileExists{Optimistic.ttf}{\useoptimistictrue}{}
\fi
\ifuseoptimistic
  \usepackage[no-math]{fontspec}
  \DeclareRobustCommand{\sffamily}{\fontencoding{TU}\fontfamily{\sfdefault}\selectfont}
  \normalfont
\else
  \DeclareFontFamily{T1}{metasans}{}
  \DeclareFontShape{T1}{metasans}{m}{n}{<-> s * [0.855] Inter-Bold-tlf-t1}{}
  \DeclareFontShape{T1}{metasans}{b}{n}{<-> s * [0.855] Inter-Bold-tlf-t1}{}
  \renewcommand{\sfdefault}{metasans}
\fi
\ifXeTeX
  \usepackage{newunicodechar}
  \newunicodechar{–}{\textendash}
  \newunicodechar{é}{\'{e}}
  \newunicodechar{á}{\'{a}}
\else
\fi

\newcommand{\method}{\mbox{NoLA-VAE}}
\usepackage{xspace,amsmath,amssymb}
\usepackage[shortlabels,inline]{enumitem}
\usepackage{needspace,array,adjustbox,colortbl,anyfontsize,wrapfig,pifont}
\usepackage{pgfplots}
\usepgfplotslibrary{fillbetween,groupplots}
\pgfplotsset{compat=1.18}
\usetikzlibrary{arrows.meta,calc,positioning,shapes.geometric}
\newcommand{\oursrow}{\rowcolor{oursrow}}
\newcommand{\mup}{$\uparrow$}
\newcommand{\mdown}{$\downarrow$}
\newcommand{\cmark}{\ding{51}}
\newcommand{\xmark}{\ding{55}}

\definecolor{paperink}{HTML}{142C40}
\definecolor{paperblue}{HTML}{075EAA}
\definecolor{paperrule}{HTML}{627D90}
\definecolor{paperline}{HTML}{C5D4DF}
\definecolor{paperstripe}{HTML}{F4F7FA}
\definecolor{oursrow}{HTML}{E4EFF9}
\definecolor{citecolor}{HTML}{0865A9}
\definecolor{metabg}{HTML}{F0F5F9}

\titleformat{\section}{\Large\sffamily\bfseries\color{paperink}}
  {\textcolor{paperblue}{\thesection}}{.72em}{}
\titleformat{\subsection}{\large\sffamily\bfseries\color{paperink}}
  {\textcolor{paperblue}{\thesubsection}}{.75em}{}
\titleformat{\subsubsection}{\normalsize\sffamily\bfseries\color{paperink}}
  {\textcolor{paperblue}{\thesubsubsection}}{.8em}{}
\titleformat*{\paragraph}{\itshape\color{paperink}}
\titlespacing*{\section}{0pt}{13pt plus 2pt minus 2pt}{7pt plus 1pt}
\titlespacing*{\subsection}{0pt}{11pt plus 2pt minus 2pt}{5pt plus 1pt}
\titlespacing*{\subsubsection}{0pt}{9pt plus 1pt minus 1pt}{4pt plus 1pt}

\DeclareCaptionFormat{paper}{\textcolor{paperblue}{#1}\hspace{.6em}#3}
\AtBeginEnvironment{tabular}{\arrayrulecolor{paperrule}}
\AtBeginEnvironment{tabular*}{\arrayrulecolor{paperrule}}

\makeatletter
\DeclareRobustCommand{\supp}{\textcolor{citecolor}{Supp}\@ifnextchar.{}{.\@}}
\def\ps@paper{\let\@oddhead\@empty\let\@evenhead\@empty
  \def\@oddfoot{\ifnum\value{page}>1
      {\color{paperline}\leaders\hrule height 2.8pt depth -2.4pt\hfill}\kern 9pt
    \else\hfill\fi
    {\color{paperink}\sffamily\small\thepage}}\let\@evenfoot\@oddfoot}
\makeatother

\newcommand{\grouphead}[1]{\textcolor{paperink}{#1}}

\newcommand{\methodgraphic}[2]{\begingroup
  \setlength{\unitlength}{1bp}\resizebox{#1}{!}{\csname modelpanel:#2\endcsname}\endgroup}
\newcommand{\modelTag}[7]{\put(#1,#2){\makebox[0pt][#3]{\color[HTML]{#4}\usefont{T1}{ptm}{#5}{n}\fontsize{#6bp}{#6bp}\selectfont#7}}}

\expandafter\def\csname modelpanel:figures/fig01.pdf\endcsname{\begin{picture}(241.0000,114.0000)\put(0,0){\includegraphics[pagebox=cropbox,width=241.0000bp,height=114.0000bp]{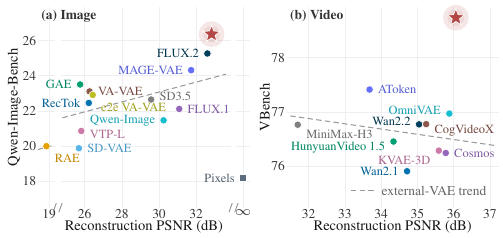}}\modelTag{93.285}{95.285}{r}{B24745}{m}{6.450}{\method{}}\modelTag{210.556}{103.187}{r}{B24745}{m}{6.450}{\method{}}\end{picture}}
\expandafter\def\csname modelpanel:figures/fig04-06.pdf\endcsname{\begin{picture}(500.0000,91.0000)\put(0,0){\includegraphics[pagebox=cropbox,width=500.0000bp,height=91.0000bp]{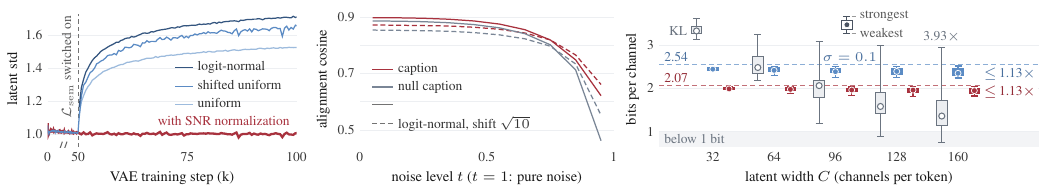}}\modelTag{191.154}{39.366}{l}{333333}{m}{6.476}{uniform (\method{})}\modelTag{319.600}{39.85}{l}{942C37}{m}{6.000}{\method{} ($\sigma=0.15$)}\end{picture}}
\expandafter\def\csname modelpanel:figures/fig18.pdf\endcsname{\begin{picture}(233.0000,119.0000)\put(0,0){\includegraphics[pagebox=cropbox,width=233.0000bp,height=119.0000bp]{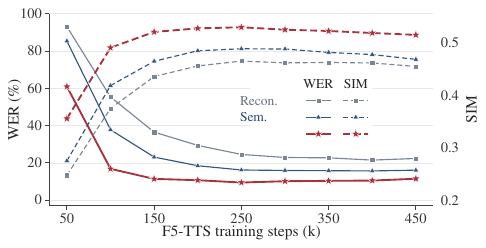}}\modelTag{115.200}{52.537}{l}{A8323E}{m}{5.860}{\method{}}\end{picture}}
\expandafter\def\csname modelpanel:figures/fig09.pdf\endcsname{\begin{picture}(474.0000,207.7500)\put(0,0){\includegraphics[pagebox=cropbox,width=474.0000bp,height=207.7500bp]{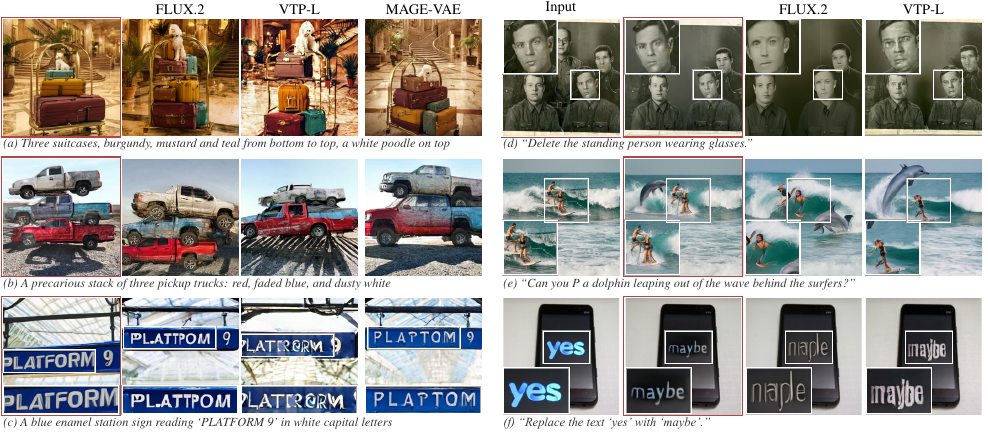}}\modelTag{29.197}{200.708}{c}{B24745}{b}{6.850}{\method{}}\modelTag{327.842}{200.708}{c}{B24745}{b}{6.850}{\method{}}\end{picture}}
\expandafter\def\csname modelpanel:figures/fig15.pdf\endcsname{\begin{picture}(470.2000,232.1290)\put(0,0){\includegraphics[pagebox=cropbox,width=470.2000bp,height=232.1290bp]{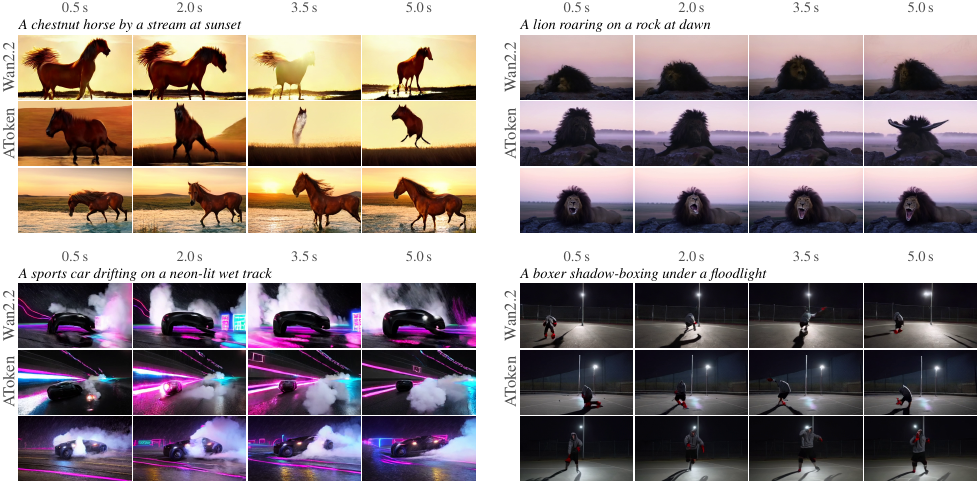}}\modelTag{1.641}{121.375}{l}{A8323E}{b}{6.050}{\rotatebox{90}{\resizebox{29.30bp}{!}{\method{}}}}\modelTag{242.478}{121.375}{l}{A8323E}{b}{6.050}{\rotatebox{90}{\resizebox{29.30bp}{!}{\method{}}}}\modelTag{1.641}{2.093}{l}{A8323E}{b}{6.050}{\rotatebox{90}{\resizebox{29.30bp}{!}{\method{}}}}\modelTag{242.478}{2.093}{l}{A8323E}{b}{6.050}{\rotatebox{90}{\resizebox{29.30bp}{!}{\method{}}}}\end{picture}}
\expandafter\def\csname modelpanel:figures/fig03.pdf\endcsname{\begin{picture}(270.0000,109.0000)\put(0,0){\includegraphics[pagebox=cropbox,width=270.0000bp,height=109.0000bp]{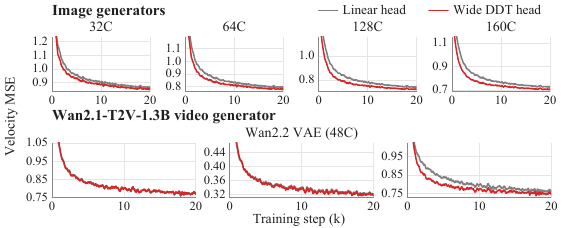}}\modelTag{59.495}{43.000}{c}{1F1F1F}{m}{6.750}{\method{} (48C)}\modelTag{230.095}{43.000}{c}{1F1F1F}{m}{6.750}{\method{} (160C)}\end{picture}}

\usepackage[bookmarksopen,bookmarksopenlevel=1]{hyperref}
\usepackage[capitalize,nameinlink]{cleveref}
\hypersetup{
  colorlinks, linkcolor=citecolor, citecolor=citecolor, urlcolor=citecolor,
  pdftitle={Noisy Latent Semantics Matter: Pushing the Reconstruction-Diffusability Frontier of VAEs for Multimodal Synthesis},
  pdfauthor={Shilong Zhang, Shoufa Chen, Yatai Ji, Hui Ding, Wei Peng, Fanny Yang, Lu Guo, Mindi Yuan, Wei Liu, Ping Luo}
}
\crefname{section}{Sec.}{Secs.}
\Crefname{section}{Section}{Sections}
\crefname{table}{Tab.}{Tabs.}
\Crefname{table}{Table}{Tables}
\setlist{leftmargin=*,noitemsep}
\title{\color{paperink}Noisy Latent Semantics Matter: Pushing the Reconstruction--Diffusability Frontier of VAEs for Multimodal Synthesis}
\DeclareRobustCommand{\authorprofile}[2]{\href{#1}{\textcolor{paperink}{#2}}}
\author[1,3]{\authorprofile{https://openreview.net/profile?id=~Shilong_Zhang1}{Shilong~Zhang}}
\author[2]{\authorprofile{https://openreview.net/profile?id=~Shoufa_Chen1}{Shoufa~Chen}}
\author[1,2]{\authorprofile{https://openreview.net/profile?id=~Yatai_Ji1}{Yatai~Ji}}
\author[3,\dagger]{\authorprofile{https://openreview.net/profile?id=~Hui_Ding1}{Hui~Ding}}
\author[2]{\authorprofile{https://openreview.net/profile?id=~Wei_Peng4}{Wei~Peng}}
\author[2]{\authorprofile{https://openreview.net/profile?id=~Fanny_Yang4}{Fanny~Yang}}
\author[2]{\authorprofile{https://openreview.net/profile?id=~Lu_Guo6}{Lu~Guo}}
\author[2]{\authorprofile{https://openreview.net/profile?id=~Mindi_Yuan1}{Mindi~Yuan}}
\author[2]{\authorprofile{https://openreview.net/profile?id=~Wei_Liu1}{Wei~Liu}}
\author[1]{\authorprofile{https://openreview.net/profile?id=~Ping_Luo2}{Ping~Luo}}
\affiliation[1]{The University of Hong Kong}
\affiliation[2]{Meta AI}
\affiliation[3]{Meta Superintelligence Labs}
\abstract{\ifXeTeX\spaceskip=.311em plus .16em minus .122em\relax\fi
\NolaAbstract}
\fi
\begin{document}
\maketitle
\iflatexml
\begin{abstract}
\NolaAbstract
\end{abstract}
\else
\enlargethispage{9pt}
\begingroup
  \renewcommand{\thefootnote}{\fnsymbol{footnote}}\footnotetext[0]{\NolaDisclosure\quad
  \mbox{\textsuperscript{\textdagger}\,Project lead.}}
\endgroup
\fi

\section{Introduction}
\label{sec:introduction}

{\ifXeTeX\spaceskip=.30em plus .16em minus .14em\fi Latent diffusion models~\citep{rombach2022high}, which generate in the latent space of a frozen variational
autoencoder (VAE), are the mainstream approach to image and video generation. The VAE is usually trained
only for reconstruction, yet better reconstruction often comes with worse diffusability (latents harder for a
generator to model)~\citep{yao2025vavae,skorokhodov2025improving}. Recent work finds that latents with good
representations let the generator converge faster and generate better. Some works align the latent with a
pretrained representation encoder while training the
VAE~\citep{yao2025vavae,xu2025exploring,liu2026geometric,niu26_interspeech}; others adapt a pretrained
representation encoder into the
tokenizer~\citep{rae,shi2025latent,chen2025aligning,zhang2025psvae,gao2026one,bi2025vfm,tong2026scaling,singh2026improved,ICLR2026_c9c988de}.\par}

Most of these methods make good representations easy to compute from the clean latent $z_0$. That is
enough for understanding, which reads clean and complete inputs. A generator, however, reads a noisy latent
$z_t=(1-t)z_0+t\epsilon$ at different noise levels, where part of the image information is already lost.
Good representations for generation must therefore remain easy to compute from noisy latents, which clean
alignment does not ensure. We build \emph{noisy semantic learning}
on this insight (\cref{fig:noisy-latent-alignment}): during VAE training, the latent is noised
along the same interpolation as in generator training, and a temporary semantic denoiser aligns the noised latent with pretrained
representations.

Simply noising the latent, however, falls short. RecTok~\citep{shi2025rectok} also recognizes the role of
noisy latent semantics, but it naively noises the raw latent and aligns it with representation-encoder
features, and its performance remains unremarkable (\cref{fig:overview}). Four obstacles hold noisy semantic learning back; overcoming them unlocks its
potential. (i)~\emph{Information hacking.} The encoder can lower the alignment loss by
enlarging its latent to drown out the noise, so noisy semantic learning tends to fall back to clean latent alignment.

\iflatexml
\begin{figure}\centering
\includegraphics[width=0.75\linewidth]{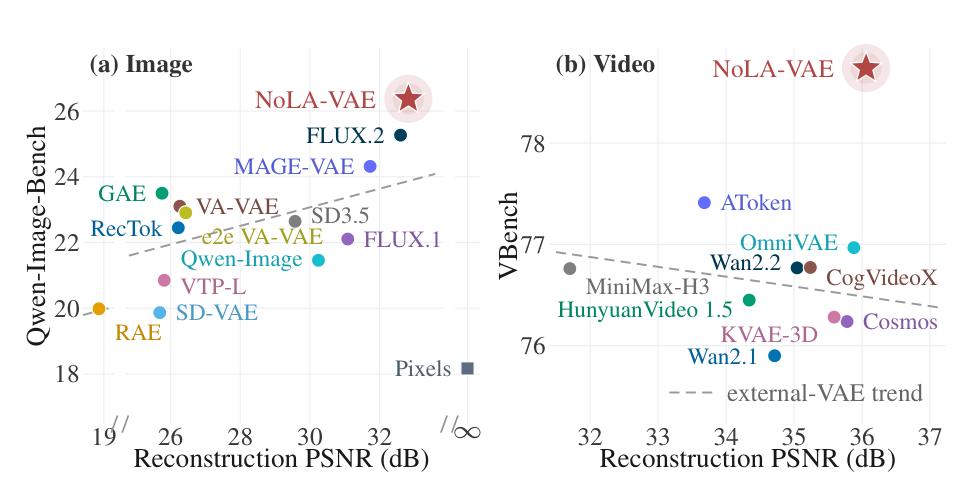}
\else
\newpage
\begingroup
\setlength{\columnsep}{12pt}
\setlength{\intextsep}{7pt}
\begin{wrapfigure}{r}{0.50\linewidth}
\captionsetup{font=footnotesize}
\centering
\methodgraphic{\linewidth}{figures/fig01.pdf}
\fi
\caption{\textbf{Reconstruction--diffusability frontier for images and video.} Each point is a generator trained on
one frozen VAE, plotted as its generation score against the VAE's reconstruction PSNR. \method{} ($\bigstar$) lies
above the trend of the external VAEs (dashed) in both modalities. The pixel baseline uses $16\times16$ RGB patches.
See \supp{} for the setup.}
\label{fig:overview}
\iflatexml
\end{figure}
\else
\end{wrapfigure}
\fi
\leavevmode We therefore normalize the latent before adding noise, fixing its signal-to-noise ratio (SNR normalization). (ii)~\emph{High-noise bias.} The usual noise-level prior
comes from diffusion transformer (DiT)~\citep{peebles2023scalable} training, which focuses on the intermediate noise levels considered hardest and shifts them towards a low SNR~\citep{esser2024scaling}. At high noise, however, the noise masks most of the VAE's signal, so the
supervision barely shapes the latent; we sample the noise level uniformly instead (uniform noise sampling). (iii)~\emph{Clean-target
confusion.} The target is computed from the clean image, but noise erases part of the information that
determines it, so the latent receives gradients toward representations it cannot recover. The semantic
denoiser therefore also reads the caption (caption conditioning), supplying part of the missing information and reducing this optimization noise.
(iv)~\emph{Channel imbalance.} As a KL-regularized latent~\citep{rombach2022high} widens, its channels carry increasingly uneven
information and likely lose it at different rates along the noise interpolation. We replace KL with an equal-capacity
constraint: clipping the latent and adding fixed noise gives every channel the same capacity.
\iflatexml
\par
\else
\par\endgroup
\fi

We further propose a principle for choosing and even combining representation targets: representation teachers
that excel at different understanding tasks improve the corresponding aspects of diffusability.
Text-aware features from SigLIP2-So400m~\citep{siglipv2} and C-RADIOv4~\citep{ranzinger2026c} improve text
rendering. For video VAEs, additionally aligning the latents to a video DiT's intermediate features, which represent motion well, yields more dynamic videos.
The same principle applies locally, where face and hand targets improve identity preservation in customization
and gesture following.

We benchmark our \textbf{NoLA} (\textbf{No}isy \textbf{L}atent \textbf{A}lignment) VAEs against open-source image and video VAEs.
For each VAE, we train a separate generator from scratch using the same data and a fair training recipe. As \cref{fig:overview,tab:main} show, against the 13 external image VAEs, \method{} has the highest PSNR (32.83~dB on ImageNet),
Qwen-Image-Bench (26.37), EditReward (58.4), and text rendering (65.8\% of MARIO-Eval~\citep{chen2023textdiffuser}
title words). Against the external video VAEs, \method{} has the highest PSNR and the best
generation on VBench, VideoAlign, VBench-2.0, and VideoPhy-2. \method{} also works for speech, lowering the word error rate and raising speaker similarity in zero-shot
text-to-speech. Our contributions are:
\begin{itemize}
  \item Noisy semantic learning pushes the reconstruction--diffusability frontier: \method{} clearly outperforms existing VAEs in both reconstruction and diffusability for images and videos, and the method generalizes naturally
  to speech.
  \item A clear principle guides the choice and combination of representation targets: teachers
  that excel at different understanding tasks improve the corresponding aspects of diffusability, as verified on
  text rendering, motion, facial identity preservation, and hand gesture following.
  \item Our large-scale VAE benchmark is designed around common use cases in industry. Text-to-image,
  editing, and text-to-video generators are retrained from scratch on image and video VAEs under a fair
  protocol and evaluated with a broad suite of modern metrics.
\end{itemize}

\section{Related Work}
\label{sec:related}

\noindent\textbf{Latents for diffusion.}
VAEs for
latent diffusion~\citep{rombach2022high} keep adding channels to reconstruct
better~\citep{dai2023emu,esser2024scaling,batifol2025flux,wu2025qwen,flux-2-2025,zhang2026mage}. Yet
widening poses a reconstruction--diffusability
dilemma~\citep{yao2025vavae,pmlr-v267-hansen-estruch25a,Chen_2025_ICCV,skorokhodov2025improving,xie2024sana} and
needs larger or wider generators to pay
off~\citep{esser2024scaling,ICLR2025_f062da19,rae,zhang2025psvae}. To improve diffusability, many works regularize the latent, suppressing
high frequencies~\citep{skorokhodov2025improving}, enforcing equivariance~\citep{kouzelis2025eq}, ordering
channels from coarse to fine~\citep{Chen_2025_ICCV}, or adding fixed or sampled encoder
noise~\citep{pmlr-v306-sun26c,heek2026unified,liu2026geometric}; or they make it semantic, aligning it with a
vision foundation model~\citep{yao2025vavae,xu2025exploring,liu2026geometric,11093077,zhang2026qwen},
matching a distribution derived from one~\citep{pmlr-v306-ye26o}, or pretraining with contrastive,
self-supervised, or masked objectives~\citep{yao2026towards,pmlr-v267-chen25v}. TexTok feeds the caption to its encoder and decoder~\citep{Zha_2025_CVPR}; we feed it only to the temporary denoiser.
Others turn a representation encoder into the
tokenizer~\citep{rae,shi2025latent,chen2025aligning,zhang2025psvae,gao2026one,bi2025vfm,tong2026scaling,singh2026improved,ICLR2026_c9c988de}.
Video VAEs likewise
widen~\citep{wu2025hunyuanvideo,wan2025wan,seawead2025seaweed,HaCohen2024LTXVideo,zheng2025open,chen2025dc}
and face the
dilemma~\citep{zheng2025open,10.1007/978-3-032-37189-8_11,guan2026latent,tong2026videomaetok};
remedies include spectral
constraints~\citep{skorokhodov2025improving,10.1007/978-3-032-37189-8_11,guan2026latent},
\mbox{DINOv2} or semantic
alignment~\citep{zheng2025open,zhan2026omnivae}, and frozen
representation encoders~\citep{xie2026videorae,guo2026v}.
In speech, Semantic-VAE~\citep{niu26_interspeech} aligns the latent with WavLM~\citep{chen2022wavlm},
as some codecs distill self-supervised features into their first
quantizer~\citep{zhang2024speechtokenizer,defossez2024moshi}. These latents make good representations easy to
compute from the clean latent; we argue generation also needs them from
noisy latents.

\noindent\textbf{Noise-aware tokenizers and end-to-end tuning.}
l-DeTok~\citep{yang2026latent} trains the tokenizer to reconstruct images from noised latents.
\mbox{RecTok}~\citep{shi2025rectok}, \mbox{Send-VAE}~\citep{Page2026BoostingLD}, and the concurrent
\mbox{RoAR-VAE}~\citep{yue2026roarvaeimprovinglatentdiffusability} predict foundation-model features
from noisy image latents. These studies overlook some of the obstacles we address in noisy semantic learning.
More importantly, they offer no general principle for choosing and combining teachers to improve specific
aspects of generation. Their evaluations are limited to images.
We show gains across tasks common in industry, from large-scale image and video generation to image editing
and zero-shot speech synthesis. REPA-E~\citep{leng2025repae} (end-to-end REPA~\citep{yu2025repa}), \mbox{SpeeDiff}~\citep{zhang2026speediff}, and
others~\citep{vahdat2021score,duggal2026end} train the VAE jointly with a full generator on its noisy latents. We
instead use a temporary denoiser whose noise and inputs suit the VAE; with the same architecture, \method{}
clearly outperforms REPA-E (\cref{tab:vavae}).

\noindent\textbf{Representation learning from corrupted inputs.}
Recovering clean targets from corrupted inputs is a classic
route to representations, from denoising
autoencoders~\citep{10.1145/1390156.1390294} and masked image
modeling~\citep{bao2022beit,peng2022beitv2,mae,baevski2022data2vec} to diffusion models~\citep{chen2025deconstructing}.
In particular, BEiT~v2~\citep{peng2022beitv2}, \mbox{VL-BEiT}~\citep{bao2022vl}, and \mbox{BEiT-3}~\citep{wang2023image} predict
the tokens of a CLIP-distilled tokenizer at masked patches, and EVA~\citep{evaclip,EVA02} predicts CLIP
features. Seen this way, noisy semantic learning carries this \mbox{corrupt-and-recover} pretraining into
generation: it recovers a semantic teacher's features from noised latents instead of masked patches.

\section{Method}
\label{sec:framework}

Our goal is to push the reconstruction--diffusability frontier of VAEs, where diffusability is how easily a
generator learns the latent. Reconstruction improves with the channel count, but diffusion transformers are
known to be biased against wide latents~\citep{rae,zhang2025psvae,li2025back,chen2026asymmetric}. We therefore
first build a fair generator for latents of different widths (\cref{sec:testbed}), then present noisy
semantic learning and overcome its four obstacles (\cref{sec:noisy-alignment}),
and finally show the principle for choosing and combining targets (\cref{sec:targets}).

\iflatexml
\else
\Needspace{15\baselineskip}
\fi
\iflatexml
\else
\vspace{1pt}
\fi
\subsection{A channel-debiased generation architecture}
\label{sec:testbed}
\label{sec:transfer}

{\ifXeTeX\spaceskip=0.316em plus .16em minus .125em\fi A velocity-prediction DiT with a linear head penalizes wide latents when it is small relative to the latent dimension~\citep{rae,zhang2025psvae,li2025back,chen2026asymmetric}.
The flow-matching target $v=\epsilon-z_0$~\citep{fm} contains full-rank Gaussian noise, so the backbone
must carry semantically irrelevant noise into its deeper layers. On the $\sigma=0.1$ variants of \method{}, Qwen-Image-Bench with a
linear head stays at 24.0--24.6 from 32 to 160 channels although reconstruction improves by 7~dB (\cref{tab:testbed}).
One remedy is RAE's wide, shallow DDT head~\citep{wang2025ddt}.
A long skip connection feeds $z_t$ directly to the head,
whose extra channels help model the noise component of $v$.
In our image generators, the wide head lowers velocity MSE even at 32 channels, with larger reductions for
wider latents (\cref{fig:wide-head-trainloss}). Qwen-Image-Bench shows a similar trend, with gains of 0.25 points at
32 channels and 1.2--2.1 points at 64--160, and a peak score of 26.34 at 128 channels (\cref{tab:testbed}).
The other remedy, $x$-prediction~\citep{li2025back}, targets the clean latent $z_0$, removing the noise term.
With the wide head, it yields no further gains on our VAEs, and conversion to $v$ is ill-conditioned at low noise levels~\citep{chen2026asymmetric}. Following PS-VAE~\citep{zhang2025psvae}, downstream
image and video generators therefore use a deep-fusion architecture with the wide DDT head and $v$-prediction
(details in~\supp).
As in RAE~\citep{rae} and PS-VAE~\citep{zhang2025psvae}, the image noise shift is $\sqrt{C/16}$. In our $C{=}128$ ablation,
this shift (2.83) outperforms 1.41 and 4 by 0.8 and 1.1 Qwen-Image-Bench points, respectively (\textcolor{citecolor}{Supp.~A.1.3}).
\par}

\iflatexml
\begin{figure}\centering
\includegraphics[width=1\linewidth]{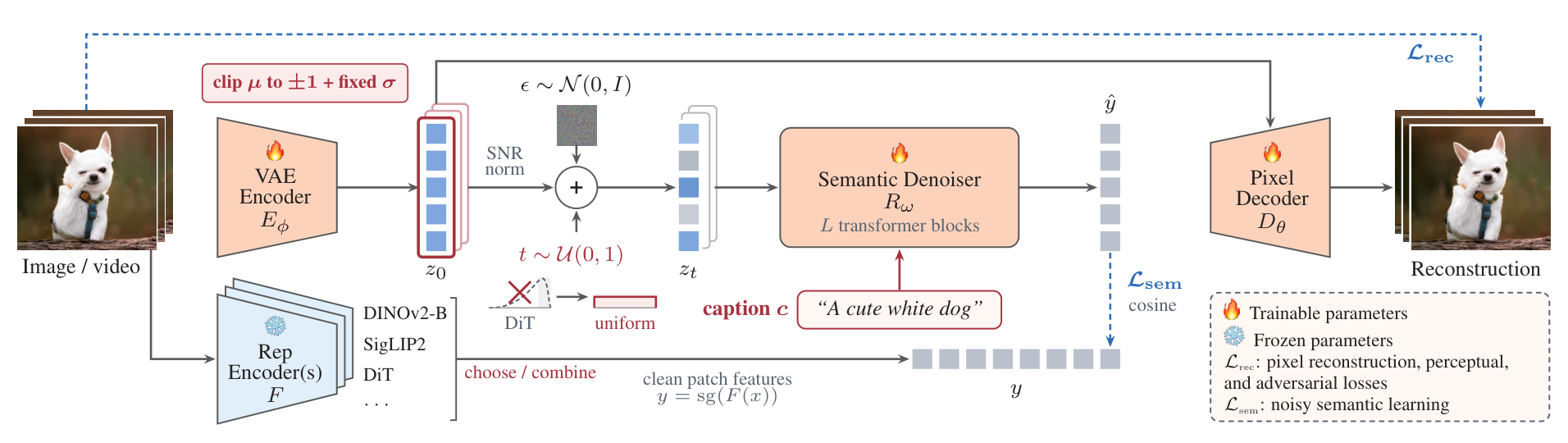}
\else
\newsavebox{\methodOverviewDiagram}
\begin{lrbox}{\methodOverviewDiagram}
\begin{minipage}{\linewidth}
\captionsetup{type=figure}
\centering
\includegraphics[width=\linewidth]{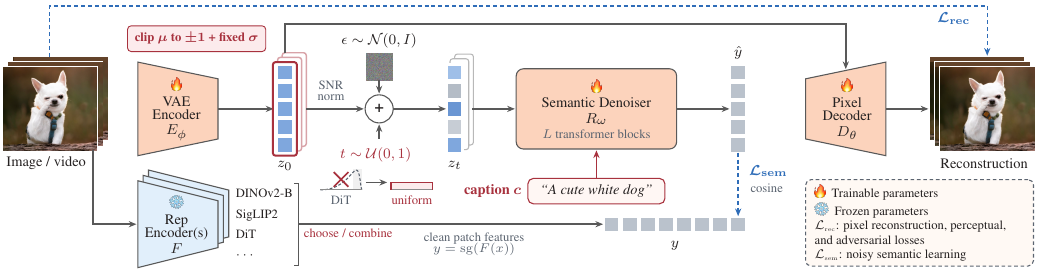}
\fi
\caption{\textbf{Noisy semantic learning for \method{}.} The encoder maps an image or a video to an
equal-capacity latent $z_0$. After SNR normalization, the latent is noised at a uniformly sampled level, without the
DiT's high-noise bias (inset), and a temporary semantic denoiser, reading the caption,
recovers the patch features of one or more frozen representation encoders, chosen by what they
understand. Only the VAE is kept.}
\label{fig:noisy-latent-alignment}
\iflatexml
\end{figure}
\begin{figure}\centering
\includegraphics[width=0.9\linewidth]{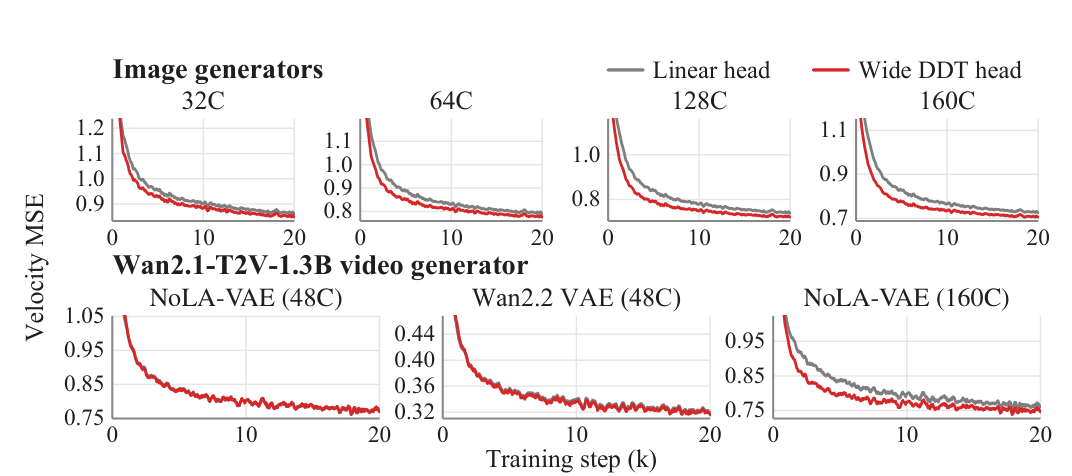}
\else
\end{minipage}
\end{lrbox}

\enlargethispage{16pt}
\vspace{3pt}
\noindent\begin{minipage}[t]{0.556\linewidth}
\vspace{0pt}\captionsetup{type=figure,font=footnotesize,skip=2pt}
\centering
\methodgraphic{\linewidth}{figures/fig03.pdf}
\fi
\caption{\textbf{Training loss with linear and wide DDT heads.} Velocity MSE (200-step moving average).
Each pair uses the same VAE and ordered batches. Image runs use $\sigma=0.1$ VAEs. The y-scales differ across panels.}
\label{fig:wide-head-trainloss}
\iflatexml
\end{figure}
\begin{table}\centering
\else
\end{minipage}\hfill\begin{minipage}[t]{0.428\linewidth}
\vspace{0pt}\captionsetup{type=table,position=top,font=footnotesize,justification=raggedright,skip=3pt}
\fi
\caption{\textbf{Generation architectures.} Qwen-Image-Bench ($\uparrow$) of the $\sigma=0.1$ channel-grid
VAEs, the RAE latent~\citep{rae}, and $16\times16$ RGB patches. Bold, underlined: best,
second best per column.}
\label{tab:testbed}
\iflatexml
\begin{tabular}{lcccccc}
\else
\centering
\footnotesize
\setlength{\tabcolsep}{1.1pt}
\renewcommand{\arraystretch}{1.09}
\begin{tabular*}{\linewidth}{@{\extracolsep{\fill}}lcccccc@{}}
\fi
\toprule
 & \multicolumn{4}{c}{\grouphead{VAE latent, channels}} & \grouphead{RAE} & \grouphead{Pixels} \\
\cmidrule(lr){2-5}\cmidrule(lr){6-6}\cmidrule(l){7-7}
Head, pred. & 32 & 64 & 128 & 160 & 768-d & 768-d \\
\midrule
\textcolor{black!55}{PSNR (dB)} & \textcolor{black!55}{27.04} & \textcolor{black!55}{29.58} & \textcolor{black!55}{32.76} & \textcolor{black!55}{33.96} & \textcolor{black!55}{18.86} & \textcolor{black!55}{$\infty$} \\
\midrule
Linear, $v$ & \underline{24.00} & 24.22 & 24.22 & 24.56 & 14.04 & 8.05 \\
Linear, $x$ & 22.88 & 24.27 & 23.88 & 23.67 & 18.43 & 15.13 \\
\addlinespace[2pt]
Wide DDT, $v$ & \textbf{24.25} & \textbf{25.45} & \textbf{26.34} & \textbf{25.99} & \underline{19.98} & \textbf{18.17} \\
Wide DDT, $x$ & 23.55 & \underline{25.34} & \underline{25.65} & \underline{25.62} & \textbf{20.35} & \underline{16.94} \\
\bottomrule
\iflatexml
\end{tabular}
\end{table}
\begin{table}\centering
\else
\end{tabular*}
\end{minipage}\par

\clearpage
\noindent\usebox{\methodOverviewDiagram}\par\medskip

\begingroup
\setlength{\columnsep}{10pt}
\setlength{\intextsep}{0pt}
\begin{wraptable}{r}{0.55\linewidth}
\captionsetup{position=top,font=footnotesize,justification=raggedright,skip=4pt}
\fi
\caption{\textbf{Effect of the wide DDT head across video VAEs.} Wan2.1-T2V-1.3B (60k EMA), linear $\to$ wide. {\scriptsize $^\dagger$\,VAE after 81-frame fine-tuning.}}
\label{tab:video-wan-head60k}
\iflatexml
\else
\centering
\normalsize
\setlength{\tabcolsep}{2.65pt}
\renewcommand{\arraystretch}{1.38}
\begin{adjustbox}{width=\linewidth}
\fi
\begin{tabular}{@{}lccc@{}}
\toprule
Benchmark & \method{} (48C) & Wan2.2 (48C) & \method{} (160C)$^\dagger$ \\
\midrule
VBench &
$77.16\!\to\!77.65\,(+0.49)$ &
$72.95\!\to\!73.46\,(+0.51)$ &
$73.49\!\to\!76.96\,\mathbf{(+3.47)}$ \\
\addlinespace[1pt]
VideoAlign &
$-1.941\!\to\!-1.898\,(+0.044)$ &
$-3.094\!\to\!-2.925\,(+0.169)$ &
$-2.621\!\to\!-2.046\,\mathbf{(+0.575)}$ \\
\addlinespace[1pt]
VBench-2.0 &
$46.72\!\to\!46.50\,(-0.23)$ &
$42.56\!\to\!43.19\,(+0.63)$ &
$47.80\!\to\!47.30\,(-0.50)$ \\
\addlinespace[1pt]
VideoPhy-2 &
$12.97\!\to\!11.68\,(-1.30)$ &
$7.16\!\to\!7.22\,(+0.06)$ &
$7.33\!\to\!12.01\,\mathbf{(+4.68)}$ \\
\bottomrule
\end{tabular}
\iflatexml
\end{table}
\else
\end{adjustbox}
\end{wraptable}
\enlargethispage{12pt}
\fi
\noindent On Wan2.1-T2V-1.3B~\citep{wan2025wan}, the loss curves nearly overlap at 48 channels
(as we expect less channel bias with larger backbones), but the wide head lowers MSE at 160.
VBench gains rise from about 0.5 to 3.47 points. VideoAlign and VideoPhy-2 gains also grow, while VBench-2.0 changes little
(\cref{fig:wide-head-trainloss,tab:video-wan-head60k}).
To cut costs across VAEs, we pair a small backbone with a wide DDT head (0.66B total),
except for Wan DiT (1.59B, \cref{sec:video-wan-transfer}) and speech (157.9M, \cref{sec:speech}).\par
\iflatexml
\else
\endgroup
\fi

\iflatexml
\else
\vspace{2pt}
\fi
\iflatexml
\else
\Needspace{9\baselineskip}
\fi
\subsection{\texorpdfstring{{Noisy semantic learning}}{Noisy semantic learning}}
\iflatexml\label{sec:snr-normalization}\label{sec:noise-sampling}\label{sec:bounded-latent}\fi\label{sec:noisy-alignment}

\paragraph{Overview.}
We describe \method{} for images; for videos, $E_\phi$, $D_\theta$, and $F$ are replaced by their video
counterparts (\cref{sec:video}).
In the reconstruction path of \cref{fig:noisy-latent-alignment} (top), the encoder $E_\phi$ maps an image $x$
to the mean $\mu=E_\phi(x)$ of a latent $z_0$ with $16\times$ spatial downsampling and $C$ channels (counted
after $2\times2$ packing), and the pixel decoder $D_\theta$ reconstructs $\widehat{x}=D_\theta(z_0)$ under
$\mathcal{L}_{\mathrm{rec}}$. In the semantic path (middle), $z_0$ is noised by the flow-matching interpolation
$z_t=(1-t)\,z_0+t\epsilon$ with $\epsilon\sim\mathcal{N}(0,I)$ and $t\in[0,1]$ ($t=1$ is pure noise),
and the semantic denoiser $R_\omega$, made of $L$ transformer blocks that also read the caption $c$, predicts
$\hat{y}$. In the teacher path (bottom), one or more frozen representation encoders $F$, offering targets with
different properties (\cref{sec:targets}), give the clean patch features $y=\operatorname{sg}(F(x))$, and the cosine loss $\mathcal{L}_{\mathrm{sem}}$ matches $\hat{y}$ to $y$.
Gradients reach the encoder through $z_t$; the denoiser and the teacher are discarded after training.

\iflatexml
\begin{figure}\centering
\includegraphics[width=0.55\linewidth]{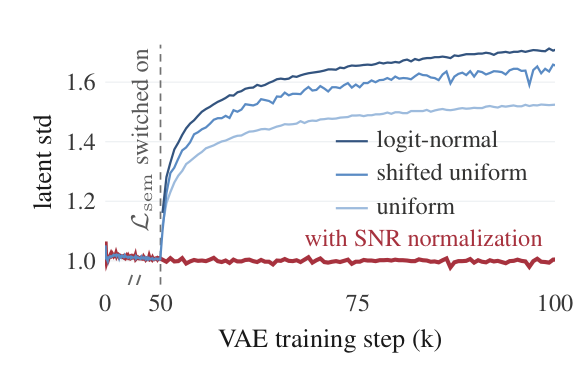}
\else
\suppressfloats[t]
\begin{figure*}[t]
\centering
\methodgraphic{\textwidth}{figures/fig04-06.pdf}
\par\nointerlineskip\captionsetup{position=bottom,font=footnotesize,justification=raggedright,skip=5pt}\begin{minipage}[t]{0.273\textwidth}
\fi
\caption{\textbf{Latent scale during VAE training (KL, 128 ch.).} Without SNR normalization, the latent grows once
$\mathcal{L}_{\mathrm{sem}}$ is switched on; with it, its scale is 1 by construction.}
\label{fig:latent-drift}
\iflatexml
\end{figure}
\begin{figure}\centering
\includegraphics[width=0.55\linewidth]{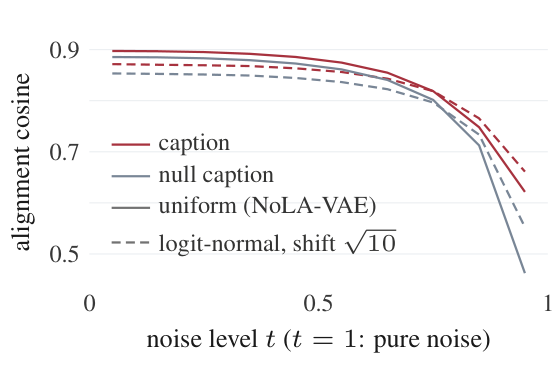}
\else
\end{minipage}\hfill
\begin{minipage}[t]{0.273\textwidth}
\fi
\caption{\textbf{Alignment with and without the caption.} Training cosine of \cref{eq:noisy-align} per $t$ bin;
DINOv2-B target. The caption helps most at high noise.}
\label{fig:caption-noise}
\iflatexml
\end{figure}
\begin{figure}\centering
\includegraphics[width=0.7\linewidth]{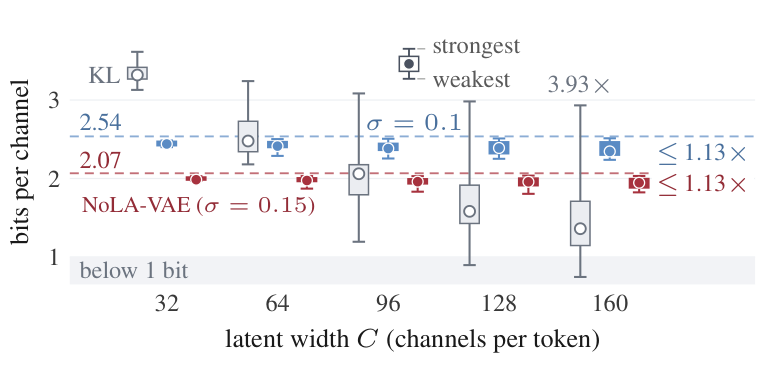}
\else
\end{minipage}\hfill
\begin{minipage}[t]{0.398\textwidth}
\fi
\caption{\textbf{Capacity used per channel by KL and equal-capacity latents as they widen.} KL channels
grow uneven, up to 3.93$\times$ apart. Equal-capacity channels stay near capacity (dashed), at most
1.13$\times$ apart.}
\label{fig:capacity}
\iflatexml
\end{figure}
\else
\end{minipage}
\end{figure*}
\fi

\iflatexml
\else
\vspace{-1.6mm}
\fi
\paragraph{SNR normalization.}
\iflatexml
\else
\label{sec:snr-normalization}
\fi
Whatever the noise level $t$ (how strongly noise is mixed in), the alignment target is always the
representation of the clean image. If nothing controls the latent scale, the encoder can lower the loss simply
by enlarging its latent: scaling it by $\alpha>1$ multiplies its signal-to-noise ratio at every $t$ by
$\alpha^2$, so the same noise hides less of it: the loss drops because the noise is effectively weaker, not because
the latent is more semantic. Noisy semantic learning as a whole thus tends to fall back to clean alignment, which
defeats its purpose. We call this \emph{information hacking}: once $\mathcal{L}_{\mathrm{sem}}$ is switched on, the
latent grows, and by a different amount under each noise sampler (\cref{fig:latent-drift}). The effective noise
levels then depend on the encoder, so noise sampling is hard to ablate. We therefore normalize the latent before
adding noise (\cref{fig:noisy-latent-alignment}, SNR norm),
\begin{equation}
z_0^{\mathrm{n}}
=
\frac{z_0-\operatorname{mean}(z_0)}{\operatorname{std}(z_0)},
\qquad
z_t^{\mathrm{n}}
=
(1-t)\,z_0^{\mathrm{n}}+t\epsilon ,
\label{eq:snr-normalization}
\end{equation}
with the mean and standard deviation taken per channel over the batch, so the SNR is $(1-t)^2/t^2$ for any noise sampler.

\iflatexml
\else
\vspace{-1.5mm}
\fi
\paragraph{Uniform noise sampling.}
\iflatexml
\else
\label{sec:noise-sampling}
\fi
The widely used noise sampling for diffusion transformers is logit-normal, with a shift towards high
noise that grows with the signal strength~\citep{esser2024scaling} (see~\supp). Our training paradigm needs noise
sampling of an entirely different nature: at high noise the representation is computed
mainly by the denoiser, while the noise largely masks the VAE's signal, so supervision there barely
shapes the latent. We instead sample the noise level uniformly, $p_{\mathrm{sem}}=\mathcal{U}(0,1)$
(\cref{fig:noisy-latent-alignment}, inset), balancing the VAE's supervision across noise levels.

\iflatexml
\else
\vspace{-1.6mm}
\fi
\begingroup
\iflatexml
\paragraph{Caption conditioning.}
\else
\setlength{\abovedisplayskip}{4pt}\setlength{\belowdisplayskip}{4pt}\setlength{\abovedisplayshortskip}{2pt}\setlength{\belowdisplayshortskip}{3pt}\setlength{\parskip}{2.5pt}\titlespacing*{\paragraph}{0pt}{11pt}{1em}\paragraph{Caption conditioning.}
\fi
The alignment target comes from the clean image, but the denoiser only ever sees a noised
input, in which part of the information needed to compute the target is erased; some gap therefore always
remains, small at moderate noise and large at high noise. On the erased part, the latent gets gradients
toward representations it cannot recover, which act as optimization noise: \emph{clean-target
confusion}. The caption $c$ (\cref{fig:noisy-latent-alignment}) supplies part of the missing information, so the denoiser explains more of the target
and less of this noise reaches the latent. It raises the alignment cosine by only
0.01 for $t<0.5$ but by 0.16 for $t\in[0.9,1]$, where the most information is erased (\cref{fig:caption-noise}).
Noisy semantic learning thus resembles masked image modeling in
BEiT~\citep{bao2022beit,peng2022beitv2}, with noise in place of masks and the caption as extra context.

\iflatexml
\else
\vspace{-1.6mm}
\fi
\paragraph{From the KL term to an equal-capacity constraint.}
\iflatexml
\else
\phantomsection\label{sec:bounded-latent}
\fi
As a KL-regularized latent widens, the KL term pushes more and more channels
towards the prior, so some channels carry much less information (\cref{fig:capacity}): from 32 to 160 channels the average channel drops from 3.35 to 1.43 bits and some channels
fall below 1 bit (see~\supp). How many bits
the latent carries thus cannot be predicted from its width (at 160 channels, 43\% of the linear extrapolation
from 32; see~\supp), and its uneven channels likely lose their information at different rates as $t$ grows. Both problems, which we call
\emph{channel imbalance}, stem from KL letting each channel set its own scale and noise. We instead fix both; we
call this the \emph{equal-capacity constraint} (\cref{fig:noisy-latent-alignment}, top):
\begin{equation}
z_0=\operatorname{clip}\!\left(\mu,-1,1\right)+\sigma\xi,
\quad
\xi\sim\mathcal{N}(0,I),
\quad
\sigma\ \text{fixed}.
\label{eq:bounded-latent}
\end{equation}
The decoder reads this noisy $z_0$; reconstruction metrics and the generator use $\operatorname{clip}(\mu,-1,1)$.
Every element then has the same capacity, 2.07 bits at $\sigma=0.15$, and we verify that our channels use
nearly all of it (87--98\%), so
the bits per token grow linearly with the width (97\% of the extrapolation at 160 channels;
see~\supp), and all channels now lose information at the same rate as $t$ grows. Sweeping the width from 32 to
160 channels, the equal-capacity constraint shows its advantage over KL especially at high channel counts, where
the KL curve flattens (0.96 Qwen-Image-Bench points at 160 channels; \cref{fig:channels}). Both the clipping and
the fixed noise matter (\cref{tab:m-constraint}).

\iflatexml
\else
\vspace{-1.6mm}
\fi
\paragraph{Final objective.}
The semantic loss compares the prediction $\hat{y}=R_\omega(z_t^{\mathrm{n}},t,c)$ of the semantic
denoiser with the clean patch features $y=F(x)$ of the representation encoder, and
the objective adds it to the reconstruction losses on $\widehat{x}$, with $z_0$
from \cref{eq:bounded-latent} and no KL term:
\begin{equation}
\begin{aligned}
\mathcal{L}&=\mathcal{L}_{\mathrm{pix}}+\mathcal{L}_{\mathrm{perc}}+\lambda_{\mathrm{adv}}\mathcal{L}_{\mathrm{adv}}
+\lambda_{\mathrm{sem}}\mathcal{L}_{\mathrm{sem}},\\
\mathcal{L}_{\mathrm{sem}}&=\mathbb{E}\Big[1-\tfrac{1}{N}\textstyle\sum_{i=1}^{N}\cos\big(\hat{y}_i,\operatorname{sg}(y_i)\big)\Big],
\end{aligned}
\label{eq:noisy-align}
\end{equation}
with $t\sim p_{\mathrm{sem}}$ and $\operatorname{sg}$ the stop-gradient. $\mathcal{L}_{\mathrm{pix}}$ is an
L1 loss, $\mathcal{L}_{\mathrm{perc}}$ is LPIPS~\citep{zhang2018unreasonable}, and $\mathcal{L}_{\mathrm{adv}}$
uses a DINO-based discriminator~\citep{ma2025unitok,zhang2025psvae} with $\lambda_{\mathrm{adv}}=0.2$
(training schedule in~\supp). The main configuration aligns images
to SigLIP2-So400m with iREPA~\citep{singh2026irepa}; for training speed, analyses and ablations use DINOv2-B (86M
against about 400M parameters) unless stated otherwise. Both use $L=12$ transformer blocks, $\lambda_{\mathrm{sem}}=1.5$,
$\sigma=0.15$, and $C=160$ (f8c40p2; \cref{tab:main} and \supp).
For videos, one denoiser with two MLP heads aligns images to DINOv2-B and every latent frame of a clip to a video
DiT, Wan2.1-T2V-1.3B~\citep{wan2025wan} (\cref{sec:video}).

\par
\iflatexml
\else
\titlespacing*{\subsection}{0pt}{8pt}{4pt}
\fi
\iflatexml
\else
\Needspace{5\baselineskip}
\fi
\subsection{\texorpdfstring{\textcolor{black}{A principle for choosing and combining targets}}{A principle for choosing and combining targets}}
\label{sec:targets}

Aligning the latent to a representation improves its diffusability. Since representations excel at different
understanding tasks, we expect them to improve different aspects of diffusability.
A target that excels at understanding a property should yield a VAE with better diffusability for that property. We illustrate this principle
with text rendering, video motion, facial identity, and hand gestures.

\par\endgroup
\iflatexml
\begin{figure}\centering
\includegraphics[width=0.95\linewidth]{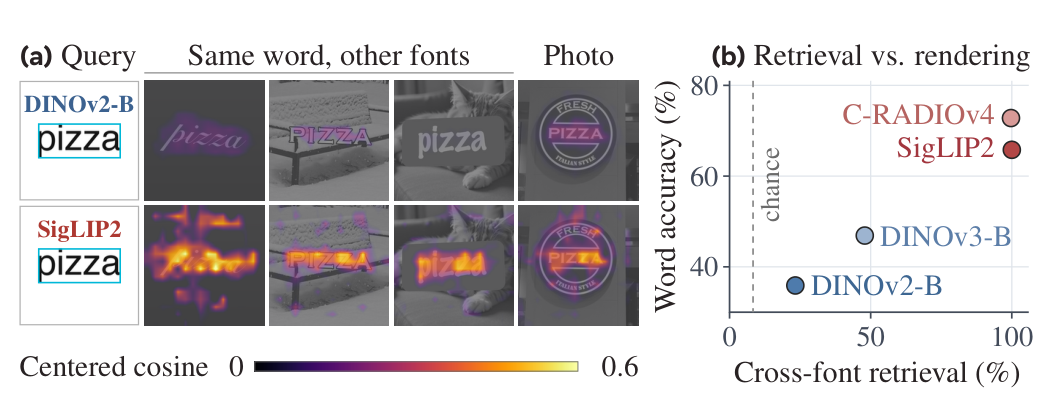}
\else
\begingroup
\setlength{\parskip}{4.5pt}\input{figures/probes}\noindent\begin{minipage}[t]{.545\linewidth}
\captionsetup{type=figure,font=small,justification=raggedright,skip=3pt}
\centering
\input{figures/fig07}
\fi
\caption{\textbf{Word identity and text rendering.} (a)~Patch similarity to the query \emph{pizza}.
(b)~Each point pairs one of four teachers with a generator trained on a VAE aligned to that teacher.
We measure \emph{understanding} ($x$-axis) by top-1 retrieval of the same word across fonts and \emph{generation} ($y$-axis) by MARIO-Eval word accuracy in generated images.}
\label{fig:text-rep-full}
\iflatexml
\end{figure}
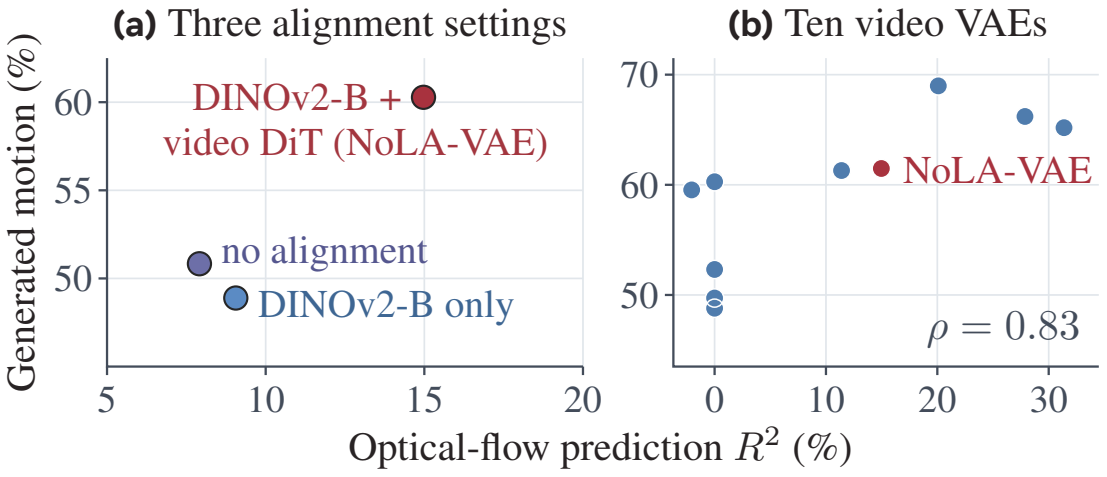
\begin{figure}\centering
\includegraphics[width=0.85\linewidth]{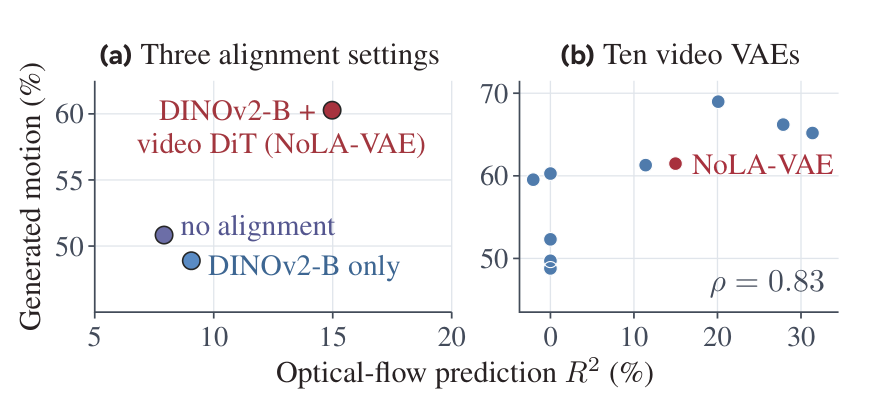}
\else
\end{minipage}\hfill\begin{minipage}[t]{.441\linewidth}
\captionsetup{type=figure,font=small,justification=raggedright,skip=3pt}
\centering
\resizebox{\linewidth}{!}{\begin{tikzpicture}[probe row]
  \path[use as bounding box] (0,0) rectangle (208,88);
  \begin{scope}[overlay]
    \node[probe title] at (62.8,6.4) {\textbf{(a)} Three alignment settings};
    \node[probe title] at (165.8,6.4) {\textbf{(b)} Ten video VAEs};
    \node[rotate=90,probe label] at (3.5,39.5) {Generated motion (\%)};
    \node[anchor=base,probe label] at (111.8,86) {Optical-flow prediction \scalebox{.76}{\normalsize$R^2$} (\%)};
    \begin{scope}[shift={(19,10.5)}]
      \probeaxes{89.5}{0/5,.33333333/10,.66666667/15,1/20}{.71428567/50,.42857140/55,.14285708/60}
      \foreach \xx/\yy/\tone in {.66493865/.12698411/A8323E,.27055605/.77777771/5B8BC4,.19415512/.66666660/6D6FA8}{
        \definecolor{dotcolor}{HTML}{\tone}
        \filldraw[fill=dotcolor,draw=black!85,line width=.4bp]
          ({89.5*\xx},{58*\yy}) circle[radius=2.18bp];
      }
      \node[anchor=east] at (55.4,7.25) {\textcolor[HTML]{A3363F}{DINOv2-B +}};
      \node[anchor=east] at (83,16.3) {\textcolor[HTML]{A3363F}{video DiT (\method{})}};
      \node[anchor=west] at (21.5,36.9) {\textcolor[HTML]{55578F}{no alignment}};
      \node[anchor=west] at (28.4,47.0) {\textcolor[HTML]{3E6693}{DINOv2-B only}};
    \end{scope}
    \begin{scope}[shift={(125.5,10.5)}]
      \probeaxes{80}{.09685737/0,.35863837/10,.62041936/20,.88220036/30}{.76786036/50,.41071622/60,.05357207/70}
      \def\motionpoints{201.377/27.067/4F7CAD,183.578/23.032/4F7CAD,
         144.074/12.029/4F7CAD,99.970/42.472/4F7CAD,31.658/49.441/4F7CAD,
         42.116/46.506/4F7CAD,42.113/78.050/4F7CAD,42.103/88.320/4F7CAD,
         42.106/91.988/4F7CAD,118.120/41.738/A8323E}
      \def\motionmark{({(\xx-23.325)*0.4125540188},{(\yy-2.052)*0.5229182444}) circle[radius=1.72bp]}
      \foreach \xx/\yy/\tone in \motionpoints {
        \definecolor{dotcolor}{HTML}{\tone}
        \fill[dotcolor] \motionmark;
      }
      \foreach \xx/\yy/\tone in \motionpoints {
        \draw[white,line width=.28bp] \motionmark;
      }
      \node[anchor=west] at (43.2,21.0) {\textcolor[HTML]{A8323E}{\method{}}};
      \node[anchor=east,text=probetick] at (76.5,51.0) {\scalebox{.80}{\normalsize$\rho=0.83$}};
    \end{scope}
  \end{scope}
\end{tikzpicture}}\ignorespaces
\fi
\caption{\textbf{Optical flow and generated motion.} Across (a)~three alignment settings and (b)~ten VAEs, we measure \emph{understanding} ($x$-axis) by how well a linear probe predicts optical flow from VAE latents ($R^2$) and \emph{generation} ($y$-axis) by VBench dynamic degree, the share of generated clips judged to move.}
\label{fig:motion-probes}
\iflatexml
\end{figure}
\else
\end{minipage}\par\vspace{2pt}
\fi

\noindent\textbf{Text.}
With DINOv2-B, \method{} excels on natural images (\cref{tab:teacher}) but renders text no better than
common community-released VAEs (35.9\% of MARIO-Eval~\citep{chen2023textdiffuser} words; see~\supp). DINOv2-B features
barely tell words apart (\cref{fig:text-rep-full}a). They retrieve the same word for only 23\% of
queries (chance 8\%). SigLIP2-So400m, trained with image--text and captioning
losses~\citep{siglipv2}, retrieves it for every query, as does the smaller SigLIP2-B (see~\supp). Aligning to SigLIP2-So400m, our main image target, raises text rendering from 35.9\% to 65.8\% (\cref{tab:teacher}). DINOv2-B and DINOv3-B~\citep{dinov3} both trail SigLIP2 in word retrieval and text rendering
(\cref{fig:text-rep-full}b). C-RADIOv4-SO400M~\citep{ranzinger2026c}, distilled in part from SigLIP2-g,
shares SigLIP2's strength in both.
\par

\noindent\textbf{Motion.}
A video DiT's intermediate tokens encode motion explicitly.
A per-token linear probe explains 64\% of the variance in optical flow, versus 0\% for DINOv2-B (\textcolor{citecolor}{Tab.~S6}). In joint image and video training, aligning images to DINOv2-B, with no target for video clips, improves static semantics but adds no motion (dynamic degree
48.9 against 50.8 unaligned). Also aligning every latent frame to the video DiT raises
the latents' optical-flow prediction $R^2$ from 9.1\% to 15.0\%, and generated motion follows
(dynamic degree 60.3; \cref{fig:motion-probes}a). Pairing the two gives the highest VBench score (\cref{tab:video-zoo}).
Across ten VAEs, the $R^2$ of a linear probe predicting optical flow from the latents correlates strongly
with the VBench dynamic degree of generated videos (Spearman \(\rho=0.83\), \(p=0.005\), \cref{fig:motion-probes}b).
For VAEs with undisclosed training recipes, this probe can reveal differences in motion encoding
that may partly reflect the choice of alignment teacher.

\noindent\textbf{Region-specific targets.}
We apply this principle locally by keeping the image-wide SigLIP2 target and adding a head that pools denoiser
features inside a region box to predict a frozen expert's features of the clean crop. In separate runs, we use
AdaFace~\citep{9880230} identity embeddings for faces or spatial HaMeR~\citep{pavlakos2024reconstructing} backbone features for hands. More details in the~\textcolor{citecolor}{Supp}. These \method{} variants improve
identity preservation and gesture following, respectively (\cref{sec:region-teachers}).

A target improves the generation of what it understands. We can therefore use inexpensive probes to
choose targets before VAE training and combine those with complementary strengths (\cref{fig:noisy-latent-alignment}).
\iflatexml
\par
\else
\par\endgroup
\fi

\section{Experiments}
\label{sec:experiments}

To make every comparison fair, all VAEs in each comparison share the same
generator, data, and hyperparameters (see~\supp); only the noise-sampling shift follows each VAE's channel count,
as in RAE~\citep{rae}. \method{} pushes the reconstruction--diffusability frontier for both images and videos, and
the recipe generalizes naturally to speech.

\iflatexml
\else
\Needspace{10\baselineskip}
\fi
\subsection{Image generation and editing}

\textbf{Setup.}
\iflatexml\label{sec:main-results}\fi\label{sec:setup}
\method{} uses the standard
convolutional LDM architecture~\citep{rombach2022high,podell2023sdxl,esser2024scaling,batifol2025flux,flux-2-2025};
we train it from scratch on
CC12M~\citep{changpinyo2021conceptual} at $256\times256$. For \method{} and each of the 13 external
VAEs~\citep{rombach2022high,esser2024scaling,batifol2025flux,wu2025qwen,flux-2-2025,yao2025vavae,leng2025repae,shi2025rectok,yao2026towards,liu2026geometric,zhang2026mage,rae},
we train a generator with the same architecture (\cref{sec:testbed}) for 480k steps, long enough to converge, on 25.2M image and
editing pairs, and evaluate reconstruction on ImageNet.
Our primary text-to-image benchmark, Qwen-Image-Bench~\citep{li2026qwen} (QIB), has the broadest coverage (1,000 prompts, 5 dimensions, 23 categories). We also evaluate generation on GenEval~\citep{ghosh2024geneval},
editing on GEdit-Bench~\citep{liu2025step1x} scored by two editing reward models
(RationalRewards~\citep{wang2026rationalrewards}, EditReward~\citep{wu2025editreward}), text rendering on MARIO-Eval~\citep{chen2023textdiffuser},
and text editing on TextEdit~\citep{tian2026internvl}. More training and evaluation details can
be found in~\supp.

\iflatexml
\begin{figure}\centering
\includegraphics[width=1\linewidth]{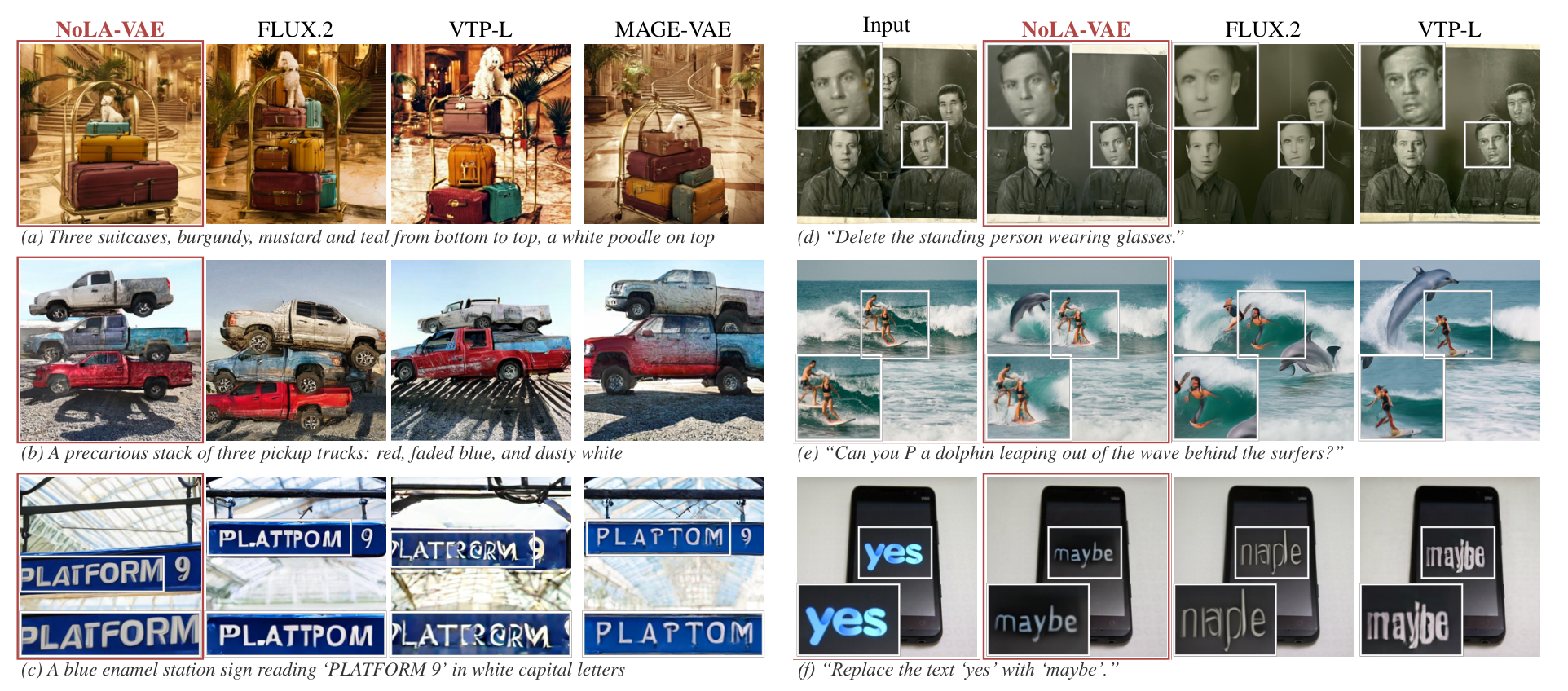}
\else
\newsavebox{\imageSamplesPlate}
\begin{lrbox}{\imageSamplesPlate}
\begin{minipage}{\linewidth}
\captionsetup{type=figure,position=bottom,skip=4pt}
\centering
\methodgraphic{\linewidth}{figures/fig09.pdf}
\fi
\caption{\textbf{Image samples.} Selected text-to-image (a--c) and editing (d--f) examples, with the same
prompt or input and seed for every VAE. \method{} is first and MAGE-VAE last in (a--c).
In (d--f), the input is first, followed by \method{}, FLUX.2, and VTP-L. Insets enlarge the white boxes.}
\label{fig:image-samples}
\iflatexml
\end{figure}
\begin{table}\centering
\else
\end{minipage}
\end{lrbox}

\suppressfloats[t]
\begin{table*}[!t]
\begin{minipage}{\linewidth}
\captionsetup{type=table,position=top,skip=5pt}
\fi
\caption{\textbf{Image VAE comparison.} Reconstruction: ImageNet
validation~\citep{russakovsky2015imagenet}, ADM protocol~\citep{dhariwal2021diffusion}, rFID~\citep{heusel2018gans}.
Generation (QIB~\citep{li2026qwen}, GenEval~\citep{ghosh2024geneval}), editing (RR: RationalRewards~\citep{wang2026rationalrewards}, ER:
EditReward~\citep{wu2025editreward}), and text: mean of 400k--480k. Text: MARIO-Eval~\citep{chen2023textdiffuser}
title words (Words) and whole titles (Exact) read back, and TextEdit's official OCR
accuracy~\citep{tian2026internvl} (see~\supp). f$X$c$Y$p$Z$: $X\times$ downsampling, $Y$ channels, $Z\times Z$ packing; $C=YZ^2$.
$^\dagger$Training recipe is confidential. Bold, underlined: best, second best.}
\label{tab:main}
\iflatexml
\else
\centering
\footnotesize
\setlength{\tabcolsep}{3.8pt}
\renewcommand{\arraystretch}{1.16}
\begin{adjustbox}{width=\linewidth}
\fi
\begin{tabular}{llc*{11}{c}}
\toprule
& & & \multicolumn{4}{c}{\grouphead{Reconstruction}} & \multicolumn{2}{c}{\grouphead{Text-to-image}} & \multicolumn{2}{c}{\grouphead{Editing}} & \multicolumn{3}{c}{\grouphead{Text rendering \& editing}} \\
\cmidrule(lr){4-7}\cmidrule(lr){8-9}\cmidrule(lr){10-11}\cmidrule(l){12-14}
VAE & Latent & $C$ & rFID\mdown & PSNR\mup & SSIM\mup & LPIPS\mdown & QIB\mup & GenEval\mup & RR\mup & ER\mup & Words\mup & Exact\mup & TextEdit\mup \\
\midrule
RAE & f16c768p1 & 768 & 0.569 & 18.86 & 0.484 & 0.256 & 19.98 & 69.8 & 41.5 & 19.4 & 1.0 & 0.1 & 5.0 \\
\rowcolor{paperstripe} MiniMax-H3 & f16c24p1 & 24 & 1.016 & 25.51 & 0.739 & 0.168 & 24.12 & 83.1 & 41.0 & 28.1 & 29.9 & 9.1 & 40.5 \\
SD-VAE & f8c4p2 & 16 & 0.746 & 25.69 & 0.725 & 0.138 & 19.87 & 79.7 & 40.1 & 24.0 & 45.0 & 20.3 & \underline{52.5} \\
\rowcolor{paperstripe} GAE & f16c32p1 & 32 & 0.464 & 25.75 & 0.758 & 0.121 & 23.50 & 78.1 & 52.6 & 53.5 & 15.1 & 2.3 & 31.4 \\
VTP-L & f16c64p1 & 64 & 0.353 & 25.82 & 0.741 & 0.133 & 20.85 & 74.0 & \underline{52.7} & \underline{54.4} & \underline{59.7} & \underline{34.5} & 45.0 \\
\rowcolor{paperstripe} RecTok & f16c128p1 & 128 & 0.475 & 26.22 & 0.770 & 0.102 & 22.45 & 79.0 & 47.5 & 41.9 & 32.3 & 11.8 & 43.5 \\
VA-VAE & f16c32p1 & 32 & 0.288 & 26.26 & 0.762 & 0.105 & 23.11 & 81.4 & 44.3 & 39.7 & 10.4 & 1.5 & 30.9 \\
\rowcolor{paperstripe} e2e VA-VAE & f16c32p1 & 32 & 0.278 & 26.43 & 0.758 & 0.114 & 22.90 & 82.2 & 47.6 & 48.0 & 40.7 & 18.9 & 47.4 \\
SD3.5$^\dagger$ & f8c16p2 & 64 & 0.207 & 29.58 & 0.856 & 0.069 & 22.64 & 81.7 & 47.7 & 45.5 & 34.6 & 13.1 & 51.6 \\
\rowcolor{paperstripe} Qwen-Image$^\dagger$ & f8c16p2 & 64 & 1.418 & 30.25 & 0.867 & 0.065 & 21.46 & 82.3 & 47.2 & 47.9 & 33.6 & 12.9 & 50.3 \\
FLUX.1$^\dagger$ & f8c16p2 & 64 & \underline{0.171} & 31.09 & 0.893 & 0.051 & 22.11 & 81.2 & 44.4 & 29.9 & 26.7 & 8.7 & 44.9 \\
\rowcolor{paperstripe} MAGE-VAE & f16c128p1 & 128 & 0.586 & 31.73 & 0.915 & \underline{0.044} & 24.32 & 83.4 & 48.6 & 50.2 & 35.5 & 15.3 & 44.0 \\
FLUX.2$^\dagger$ & f8c32p2 & 128 & \textbf{0.158} & \underline{32.61} & \underline{0.917} & \textbf{0.032} & \underline{25.27} & \underline{83.9} & 51.6 & 52.9 & 33.2 & 13.9 & 44.3 \\
\midrule
\oursrow \method{} & f8c40p2 & 160 & 0.233 & \textbf{32.83} & \textbf{0.928} & \textbf{0.032} & \textbf{26.37} & \textbf{84.4} & \textbf{53.0} & \textbf{58.4} & \textbf{65.8} & \textbf{46.5} & \textbf{58.3} \\
\bottomrule
\end{tabular}
\iflatexml
\end{table}
\begin{figure}\centering
\includegraphics[width=1\linewidth]{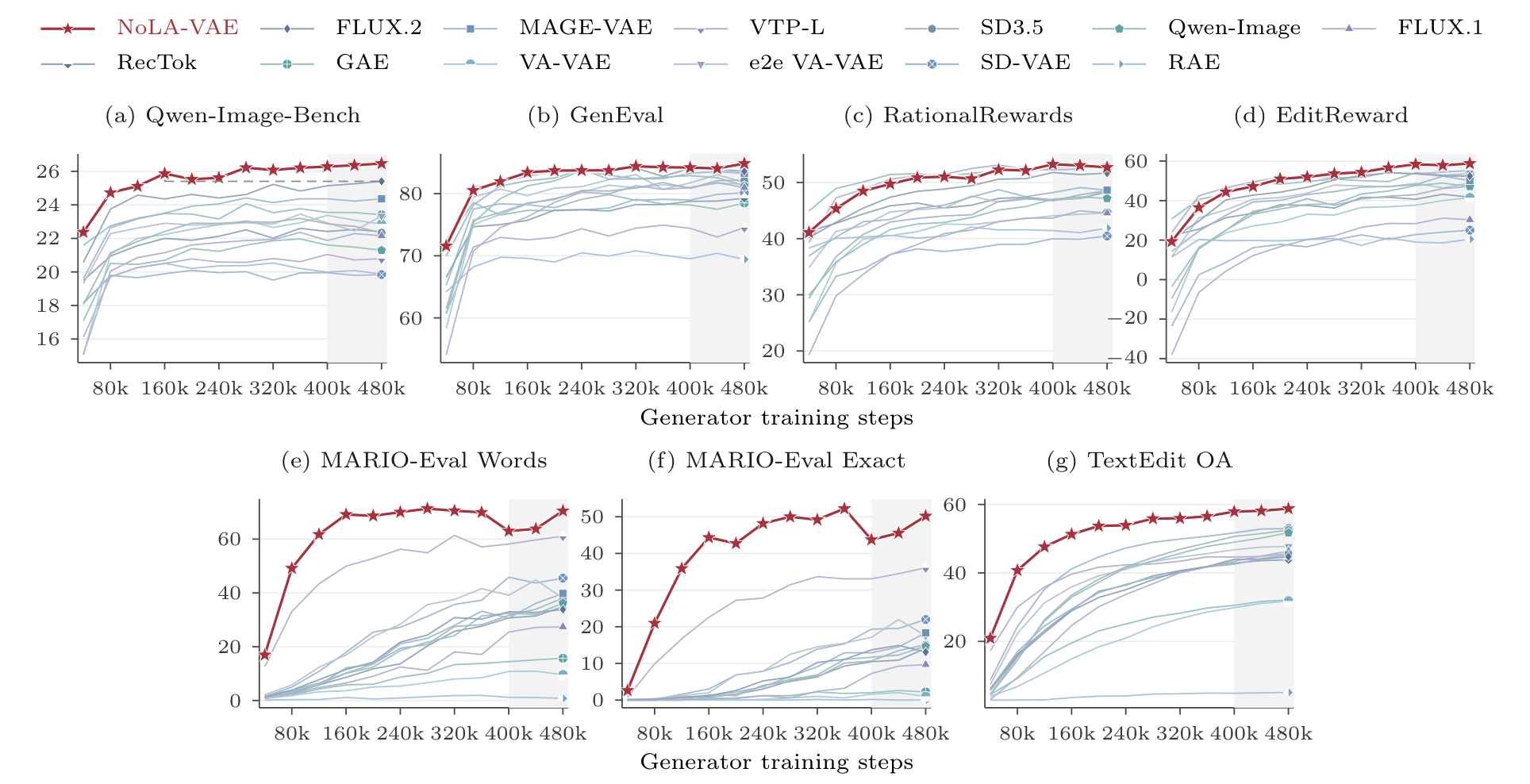}
\else
\end{adjustbox}
\end{minipage}\par\vspace{7pt}
\begin{minipage}{\linewidth}
\captionsetup{type=figure,position=bottom,skip=4pt}
\centering
\input{figures/fig10a}\par\smallskip
\input{figures/fig10b}
\fi
\caption{\textbf{Image generation and editing during training.} The curves show generator scores every 40k steps. Shading marks the checkpoints averaged in \cref{tab:main}. Panels (e, f) show
MARIO-Eval word and exact-title accuracy. Panel (g) shows TextEdit's official OCR
accuracy with PaddleOCR.}
\label{fig:curves-full}
\label{fig:conv-image}
\label{fig:curves-text}
\iflatexml
\end{figure}
\else
\end{minipage}
\end{table*}
\FloatBarrier
\fi

\noindent\textbf{Results.}
\iflatexml
\else
\phantomsection\label{sec:main-results}
\fi
Aligned to SigLIP2-So400m, \method{} has the highest PSNR (32.83~dB) and SSIM, ties for the best LPIPS (though not rFID), and leads every generation and editing metric
(\cref{tab:main}), surpassing even the strong baselines whose training recipes are confidential
($^\dagger$). On Qwen-Image-Bench, it leads the strongest external baseline by 1.10 points and ranks first among the plotted VAEs at every checkpoint
(\cref{fig:curves-full}), with the clearest gains on Creative Generation and Aesthetics ($+$2.18 and $+$2.11). It also renders text best: Qwen2.5-VL~\citep{bai2025qwen25vltechnicalreport} reads back
65.8\% of the MARIO-Eval title words, against 59.7\% for VTP-L, the best external VAE.
\method{} achieves the highest TextEdit OCR accuracy at 58.3\% (\cref{tab:main}, \cref{fig:curves-text}g).
\par\medskip

\iflatexml
\else
\noindent\begin{minipage}{\linewidth}
\fi
In line with \cref{tab:main}, the samples in \cref{fig:image-samples} show
better detail preservation, prompt following, and text rendering; more are in~\supp.
\iflatexml
\par
\else
\par\medskip
\noindent\usebox{\imageSamplesPlate}
\end{minipage}\par\smallskip
\fi

\iflatexml
\else
\Needspace{14\baselineskip}
\fi
\subsection{Region-specific experiments}
\label{sec:region-teachers}

\iflatexml
\else
\definecolor{regionControl}{HTML}{52677D}
\definecolor{regionTeacher}{HTML}{AD3E47}
\pgfplotsset{
  region control/.style={regionControl, line width=0.8pt, mark=*, mark size=0.85pt},
  region teacher/.style={regionTeacher, line width=0.9pt, mark=diamond*, mark size=1.2pt},
  face range/.style={xmin=2,xmax=378,xtick={20,180,360},
    ymin=0,ymax=60,ytick={0,20,40,60}},
  hand range/.style={xmin=282,xmax=333,xtick={285,305,330},
    ymin=20,ymax=60,ytick={20,40,60}},
}

\newcommand{\regionHandTraces}[1]{\addplot[region control]
    table[x=steps,y=#1_control]{figures/region_teachers/hands.dat};
  \addplot[region teacher]
    table[x=steps,y=#1_teacher]{figures/region_teachers/hands.dat};
}

\newcommand{\regionCurveLegend}[1]{{\scriptsize
\tikz[baseline=-0.5ex]{\draw[regionControl,line width=0.8pt] (0,0) -- (10pt,0);
  \fill[regionControl] (5pt,0) circle[radius=0.85pt];
}\,Baseline\quad
\tikz[baseline=-0.5ex]{\draw[regionTeacher,line width=0.9pt] (0,0) -- (10pt,0);
  \fill[regionTeacher] (3.75pt,0) -- (5pt,1.25pt) --
    (6.25pt,0) -- (5pt,-1.25pt) -- cycle;
}\,#1\par}
}
\pgfplotsset{region pair/.style={
  width=0.382\linewidth,height=34pt,scale only axis,
  axis x line*=bottom,axis y line*=left,axis line style={draw=black!60},
  tick align=outside,tick style={black!55},major tick length=2pt,
  tick label style={font=\fontsize{6}{7}\selectfont,inner sep=1pt,/pgf/number format/1000 sep={}},
  title style={font=\fontsize{6.5}{7.5}\selectfont\sffamily,at={(rel axis cs:0.5,1)},anchor=south,inner sep=1pt},
  ymajorgrids,grid style={draw=black!12,line width=0.3pt},
}}
\newcommand{\regionCurveAxes}[1]{\node[font=\scriptsize,anchor=south] at
    ($(regionpair c1r1.north west)!0.5!(regionpair c2r1.north east)+(0,10.5pt)$) {#1};
  \node[font=\scriptsize,anchor=north] at
    ($(regionpair c1r1.south west)!0.5!(regionpair c2r1.south east)+(0,-8.5pt)$)
    {Generator steps (k)};
}
\newcommand{\regionFaceCurves}{\regionCurveLegend{$+$ Face-ID}\begin{tikzpicture}
    \begin{groupplot}[group style={group name=regionpair,group size=2 by 1,horizontal sep=10pt,y descriptions at=edge left},region pair]
      \nextgroupplot[face range,title={(a) CelebA test}]
      \addplot[region control]
          table[x=steps,y=control]{figures/region_teachers/celeba_test.dat};
        \addplot[region teacher]
          table[x=steps,y=teacher]{figures/region_teachers/celeba_test.dat};
      \nextgroupplot[face range,title={(b) MultiID-Bench}]
      \addplot[region control]
          table[x=steps,y=control]{figures/region_teachers/multiid_bench.dat};
        \addplot[region teacher]
          table[x=steps,y=teacher]{figures/region_teachers/multiid_bench.dat};
    \end{groupplot}
    \regionCurveAxes{Identity similarity ($\times100$)}
  \end{tikzpicture}}
\newcommand{\regionHandCurves}{\regionCurveLegend{$+$ HaMeR}\begin{tikzpicture}
    \begin{groupplot}[group style={group name=regionpair,group size=2 by 1,horizontal sep=10pt,y descriptions at=edge left},region pair]
      \nextgroupplot[hand range,title={(a) Hand count}]
      \regionHandTraces{count}
      \nextgroupplot[hand range,title={(b) Gesture check}]
      \regionHandTraces{gesture}
    \end{groupplot}
    \regionCurveAxes{Pass rate (\%)}
  \end{tikzpicture}}
\noindent\begin{minipage}[t]{0.475\linewidth}
\vspace{0pt}\raggedright
\fi
We test whether region-specific targets help generators preserve facial identity and follow prompts
about hand counts and gestures.\par\smallskip
\textbf{Setup.} In separate runs, we add each target to image-wide SigLIP2~\citep{siglipv2} supervision.
Given $z_t$, we use $4{\times}4$ RoIAlign~\citep{he2017mask} to pool the shared denoiser's features in each box.
Frozen experts encode the clean crop. For faces, an MLP maps the grid to a 512-D vector matched to
AdaFace's identity embedding~\citep{9880230} by cosine loss. For hands, we predict a 1,280-D HaMeR~\citep{pavlakos2024reconstructing} feature at each location
of the $4{\times}4$ grid and average the cosine loss over all locations.
\iflatexml
\begin{figure}\centering
\includegraphics[width=0.55\linewidth]{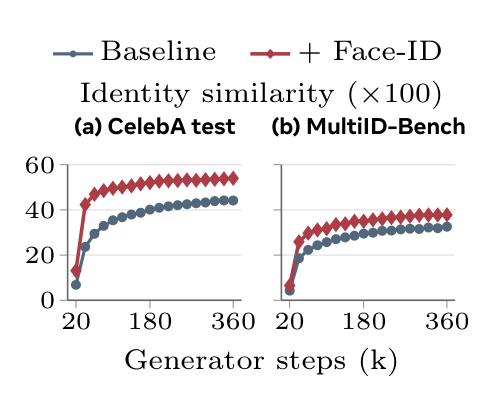}
\else
\end{minipage}\hfill\begin{minipage}[t]{0.242\linewidth}
\vspace{0pt}\captionsetup{type=figure,position=bottom,font=scriptsize,justification=raggedright,skip=4pt}
\centering
\regionFaceCurves\par
\fi
\iflatexml
\caption{\textbf{Face identity.}
  CurricularFace~\citep{huang2020curricularface} similarity
  to held-out photos of the same
  person on (a)~CelebA test and
  (b)~MultiID-Bench.}
\else
\caption{\textbf{Face identity.}\\[1.5pt]
  CurricularFace~\citep{huang2020curricularface} similarity\\
  to held-out photos of the same\\
  person on (a)~CelebA test and\\
  (b)~MultiID-Bench.}
\fi
\label{fig:region-face-curves}
\iflatexml
\end{figure}
\begin{figure}\centering
\includegraphics[width=0.55\linewidth]{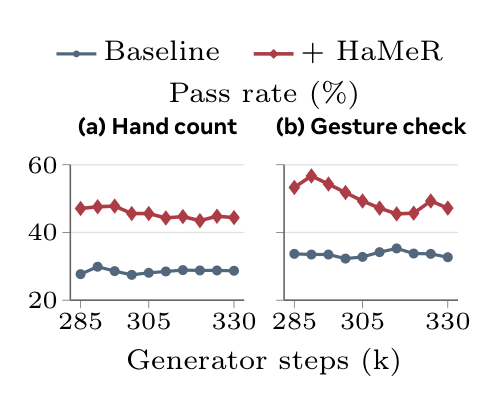}
\else
\end{minipage}\hfill\begin{minipage}[t]{0.242\linewidth}
\vspace{0pt}\captionsetup{type=figure,position=bottom,font=scriptsize,justification=raggedright,skip=4pt}
\centering
\regionHandCurves\par
\microtypesetup{protrusion=false}
\fi
\iflatexml
\caption{\textbf{Hand generation.}
  (a) Rate of detecting at least
  as many hands as requested.
  (b) Gesture-check pass rate
  on gesture prompts.}
\else
\caption{\textbf{Hand generation.}\\[1.5pt]
  \makebox[1.8em][l]{(a)}Rate of detecting at least\\
  \hspace*{1.8em}as many hands as requested.\\
  \makebox[1.8em][l]{(b)}Gesture-check pass rate\\
  \hspace*{1.8em}on gesture prompts.}
\fi
\label{fig:region-hand-curves}
\iflatexml
\end{figure}
\else
\end{minipage}\par\medskip

\definecolor{regionSampleLabel}{HTML}{4D4D4D}
\definecolor{regionSampleTeacher}{HTML}{A8323E}

\newcommand{\regionGalleryText}[1]{{\usefont{T1}{ptm}{m}{n}\fontsize{7}{8}\selectfont\color{regionSampleLabel}#1}}

\newlength{\regionFaceTileWidth}
\newlength{\regionHandTileWidth}

\newcommand{\regionFaceTile}[2]{\raisebox{\dimexpr(\depth-\height)/2\relax}{\shortstack[c]{#1\\
      \regionGalleryText{\vphantom{00.0}#2}}}}

\newcommand{\regionFaceModelLabels}{\regionGalleryText{Reference} &
  \regionGalleryText{Baseline} &
  \regionGalleryText{\bfseries\textcolor{regionSampleTeacher}{+ Face-ID}}}

\newcommand{\regionFaceTriplet}[5]{\regionFaceTile{#1}{\textit{Face sim.}} &
  \regionFaceTile{#2}{#4} &
  \regionFaceTile{#3}{\bfseries\textcolor{regionSampleTeacher}{#5}}}

\newcommand{\regionHandModelLabels}{\regionGalleryText{Baseline} &
  \regionGalleryText{\bfseries\textcolor{regionSampleTeacher}{+ HaMeR}}}

\newcommand{\regionHandCell}[1]{\raisebox{\dimexpr(\depth-\height)/2\relax}{\shortstack[c]{\rule{0pt}{\regionFaceTileWidth}\raisebox{\dimexpr(\regionFaceTileWidth-\height+\depth)/2\relax}{#1}\\
      \regionGalleryText{\vphantom{00.0}}}}}

\newcommand{\regionHandExample}[3]{\regionHandCell{\makebox[6.2pt][c]{\rotatebox{90}{\regionGalleryText{\fontsize{6.3}{7}\selectfont#1}}}} &
  \regionHandCell{#2} &
  \regionHandCell{#3}}

\fi

\newcommand{\regionTrainingAndEvaluation}{For each task, we train one VAE with the region target and one without it. Both start from
the 420k-step \method{} checkpoint and train for 100k steps on the same mix of
CC12M~\citep{changpinyo2021conceptual} and region-rich data. We train matched generators from scratch
on the two VAEs (\cref{fig:region-face-curves,fig:region-hand-curves}).
For face customization, we follow FlashFace~\citep{zhang2024flashface}
in training on reference and target photos of the same person. FlashFace conditions its U-Net through a Face
ReferenceNet. Our Qwen2.5-based DiT receives one to four clean reference latents directly alongside the caption.
The customization set contains 948,803 target photos from 27,139 identities drawn from VGGFace2~\citep{cao2018vggface2}, the CelebA~\citep{liu2015deep}
training split, MultiID-2M~\citep{xu2026withanyone}, IMDB-WIKI~\citep{Rothe-IJCV-2018}, a public Douban face collection, and X2I web photos~\citep{xiao2025omnigen}.
We measure identity similarity to held-out photos on the CelebA test split and MultiID-Bench.\par
{\ifXeTeX\spaceskip=.31em plus .16em minus .125em\fi For hand generation, we measure how often the detector finds at least as many hands as requested
(200~prompts) and how often generated images pass the gesture check (50~prompts).\par}}

\newcommand{\regionFaceResults}{At 360k steps, the face-ID target improves all three identity scores on both test sets
(\cref{tab:region-face-results}). Compared with the face-data baseline, CurricularFace
similarity increases by 9.8 points on CelebA and 5.3 on MultiID-Bench.
The face-target run exceeds the baseline's 360k score by 60k steps on CelebA and 120k on MultiID-Bench (\cref{fig:region-face-curves}).
\Cref{fig:region-face-samples} shows matched photo, \mbox{watercolor, and oil portraits.}\par}

\newcommand{\regionFaceCaption}{\iflatexml\else\captionsetup{type=table,position=top,font=footnotesize,justification=raggedright,skip=5pt}\fi
\caption{\textbf{Face identity comparison.} Cosine similarity ($\times100$) to held-out photos, with four
matched seeds per case. CelebA test uses four input references and MultiID-Bench uses one.
CF, AF and FN denote
CurricularFace~\citep{huang2020curricularface}, ArcFace-R100~\citep{Deng_2022} and FaceNet~\citep{schroff2015facenet}.}
\label{tab:region-face-results}}

\newcommand{\regionFaceTable}{%
\iflatexml
\begin{tabular}{lccc}
\else
\footnotesize
\renewcommand{\arraystretch}{1.20}
\setlength{\aboverulesep}{1.98pt}
\setlength{\belowrulesep}{2.90pt}
\setlength{\tabcolsep}{3pt}
\begin{tabular}{w{l}{\dimexpr.49\linewidth-2\tabcolsep\relax}*{3}{w{c}{\dimexpr.17\linewidth-2\tabcolsep\relax}}}
\fi
\toprule
\rowcolor{paperstripe}\multicolumn{4}{l}{\textbf{CelebA test (155)}} \\
\midrule
VAE & CF\mup & AF\mup & FN\mup \\
\midrule
\method{} (base) & 43.9 & 43.4 & 65.6 \\
$+$ Face data & 44.2 & 43.9 & 66.6 \\
\oursrow $+$ Face-ID target & 54.0 & 54.0 & 71.1 \\
\midrule
\rowcolor{paperstripe}\multicolumn{4}{l}{\textbf{MultiID-Bench (152)}} \\
\midrule
VAE & CF\mup & AF\mup & FN\mup \\
\midrule
\method{} (base) & 32.8 & 33.0 & 59.6 \\
$+$ Face data & 32.6 & 32.7 & 57.8 \\
\oursrow $+$ Face-ID target & 37.8 & 38.3 & 60.3 \\
\bottomrule
\end{tabular}\par}

\newcommand{\regionHandResults}{At 330k steps, the hand target raises the fraction of images with at least the requested number of detected hands
from \textbf{28.7\% to 44.4\%} and the gesture-check pass rate from \textbf{32.7\% to 47.2\%}.
The gesture-check gain stays above 10 percentage points from 285k to 330k (\cref{fig:region-hand-curves}), indicating more
reliable gesture following alongside the gains in meeting the requested hand count.
The clearest count gains at 320k are for close-ups and object-holding prompts (\cref{tab:region-hand-results}).
\Cref{fig:region-hand-samples} shows three requested gestures and one hand-count example.\par}

\newcommand{\regionHandCaption}{\iflatexml\else\captionsetup{type=table,position=top,font=footnotesize,justification=raggedright,skip=5pt}\fi
\caption{\textbf{Hand count and gesture accuracy.} Rates (\%) with 12 matched seeds per prompt. Hand count
requires detecting at least the requested number of hands across 200 prompts. Gesture rates use 50 prompts. The
conditional row uses images with a MediaPipe~\citep{zhang2020mediapipe} hand detection in each arm.}
\label{tab:region-hand-results}}

\newcommand{\regionHandTable}{%
\iflatexml
\begin{tabular}{lcc}
\else
\footnotesize
\renewcommand{\arraystretch}{1.06}
\setlength{\aboverulesep}{0.90pt}
\setlength{\belowrulesep}{1.25pt}
\setlength{\tabcolsep}{3pt}
\begin{tabular}{w{l}{\dimexpr.50\linewidth-2\tabcolsep\relax}*{2}{w{c}{\dimexpr.25\linewidth-2\tabcolsep\relax}}}
\fi
\toprule
\rowcolor{paperstripe}\multicolumn{3}{l}{\textbf{Overall at 330k}} \\
\midrule
Outcome & Baseline & $+$ Target \\
\midrule
Hand count & 28.7 & 44.4 \\
Gesture check & 32.7 & 47.2 \\
Gesture if hand found & 47.7 & 60.3 \\
\midrule
\rowcolor{paperstripe}\multicolumn{3}{l}{\textbf{Requested hand count by category at 320k}} \\
\midrule
Prompt category & Baseline & $+$ Target \\
\midrule
Close-ups            & 22.8 & 75.3 \\
Holding objects      & 34.0 & 57.1 \\
Gestures             & 67.8 & 74.7 \\
Instruments          & 5.0  & 5.3 \\
Daily actions        & 1.1  & 5.8 \\
Two-hand interaction & 11.1 & 13.1 \\
\bottomrule
\end{tabular}\par}

\newcommand{\regionFaceFigure}{%
\iflatexml
\centering
\includegraphics[width=0.95\linewidth]{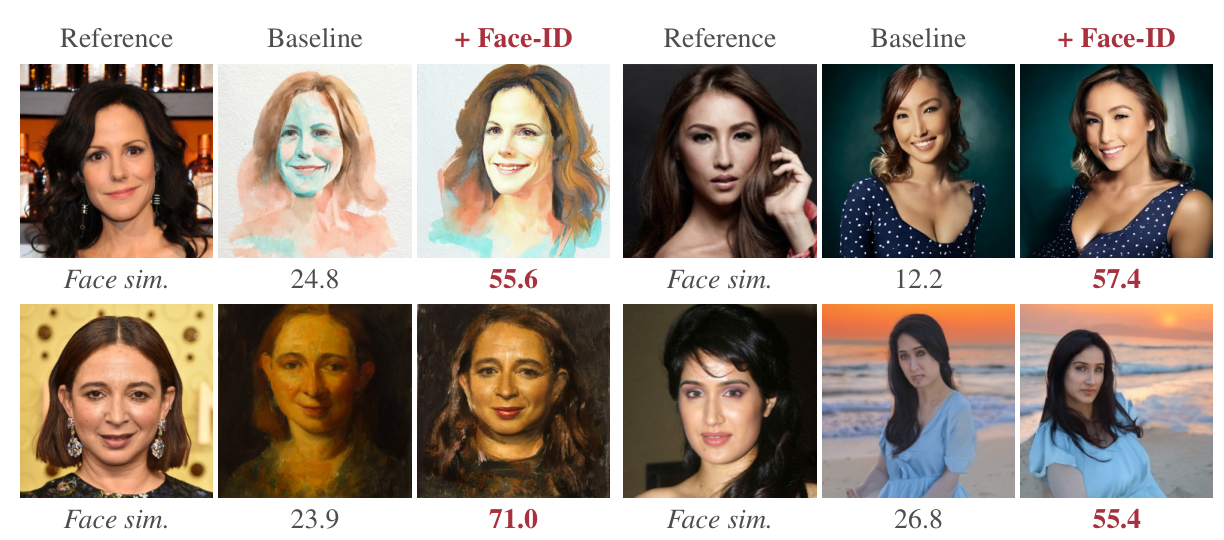}
\else
\captionsetup{type=figure,position=bottom,font=footnotesize,justification=raggedright,skip=5pt}
\centering
\begin{tabular}{@{}c@{\hspace{1.5pt}}c@{\hspace{1.5pt}}c@{\hspace{3.5pt}}c@{\hspace{1.5pt}}c@{\hspace{1.5pt}}c@{}}
\regionFaceModelLabels & \regionFaceModelLabels \\[1pt]
\regionFaceTriplet
  {\includegraphics[width=\regionFaceTileWidth]{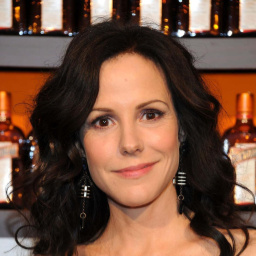}}
  {\includegraphics[width=\regionFaceTileWidth]{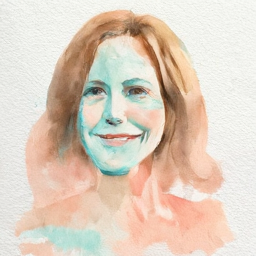}}
  {\includegraphics[width=\regionFaceTileWidth]{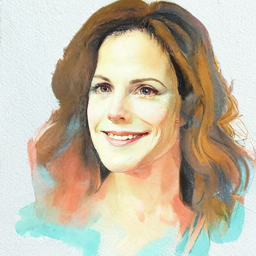}}{24.8}{55.6} & \regionFaceTriplet
  {\includegraphics[width=\regionFaceTileWidth]{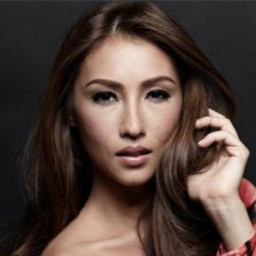}}
  {\includegraphics[width=\regionFaceTileWidth]{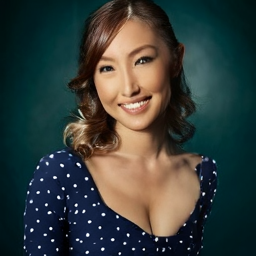}}
  {\includegraphics[width=\regionFaceTileWidth]{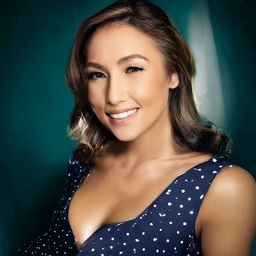}}{12.2}{57.4} \\
\noalign{\vskip 4pt}
\regionFaceTriplet
  {\includegraphics[width=\regionFaceTileWidth]{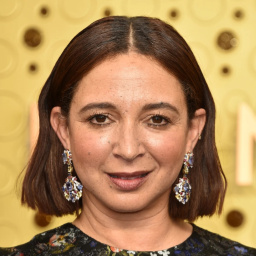}}
  {\includegraphics[width=\regionFaceTileWidth]{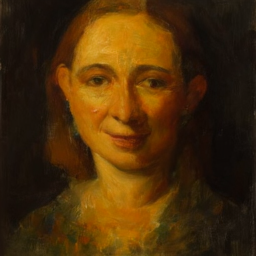}}
  {\includegraphics[width=\regionFaceTileWidth]{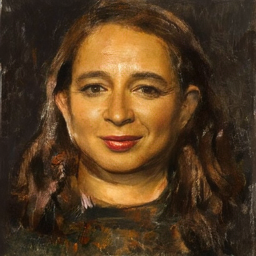}}{23.9}{71.0} & \regionFaceTriplet
  {\includegraphics[width=\regionFaceTileWidth]{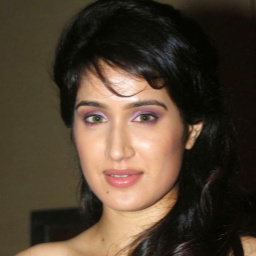}}
  {\includegraphics[width=\regionFaceTileWidth]{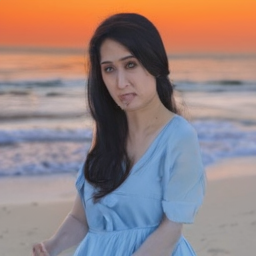}}
  {\includegraphics[width=\regionFaceTileWidth]{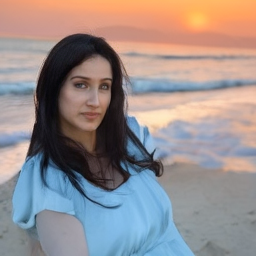}}{26.8}{55.4}
\end{tabular}\par
\fi
\caption{\textbf{Face customization comparison.} The two generators share four input references (one shown),
the prompt, and the seed. \mbox{$+$ Face-ID} adds the AdaFace target. Face sim. is CurricularFace~\citep{huang2020curricularface} cosine similarity ($\times100$)
to a held-out photo of the same identity.}
\label{fig:region-face-samples}}

\newcommand{\regionHandFigure}{%
\iflatexml
\centering
\includegraphics[width=0.73\linewidth]{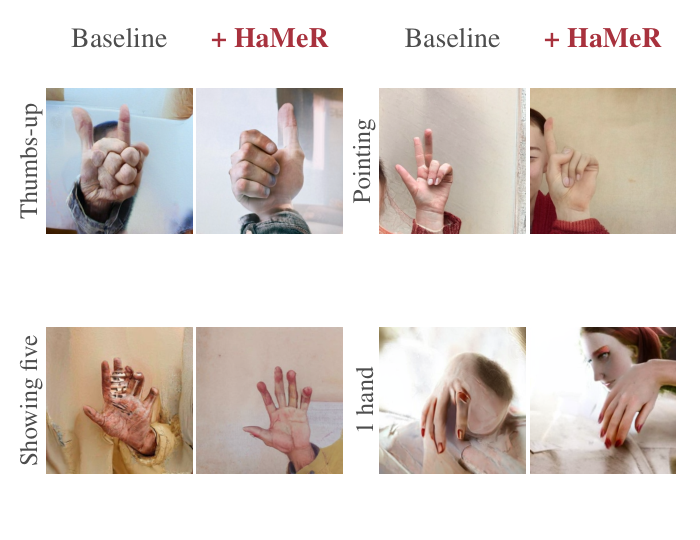}
\else
\setlength{\regionHandTileWidth}{\dimexpr(\linewidth-19pt)/4\relax}
\captionsetup{type=figure,position=bottom,font=footnotesize,justification=raggedright,skip=5pt}
\centering
\begin{tabular}{@{}c@{\hspace{0.7pt}}c@{\hspace{1.2pt}}c@{\hspace{2.4pt}}c@{\hspace{0.7pt}}c@{\hspace{1.2pt}}c@{}}
 & \regionHandModelLabels & & \regionHandModelLabels \\[1pt]
\regionHandExample{Thumbs-up}
  {\includegraphics[width=\regionHandTileWidth]{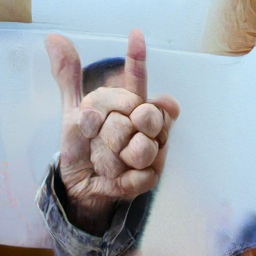}}
  {\includegraphics[width=\regionHandTileWidth]{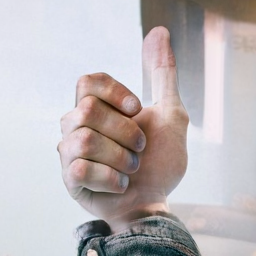}} & \regionHandExample{Pointing}
  {\includegraphics[width=\regionHandTileWidth]{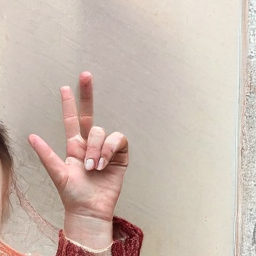}}
  {\includegraphics[width=\regionHandTileWidth]{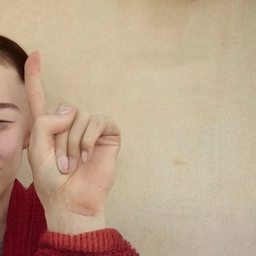}} \\
\noalign{\vskip 4pt}
\regionHandExample{Showing five}
  {\includegraphics[width=\regionHandTileWidth]{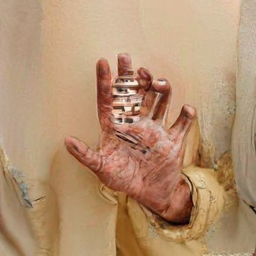}}
  {\includegraphics[width=\regionHandTileWidth]{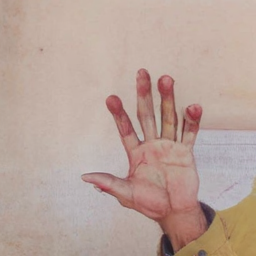}} & \regionHandExample{1 hand}
  {\includegraphics[width=\regionHandTileWidth]{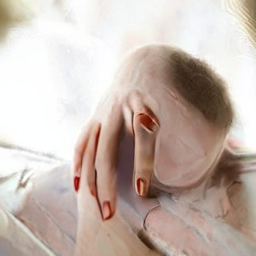}}
  {\includegraphics[width=\regionHandTileWidth]{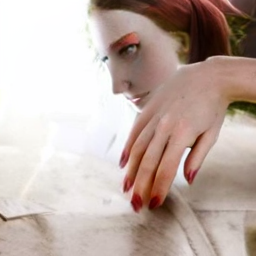}}
\end{tabular}\par
\fi
\caption{\textbf{Hand count and gesture comparison.} Full images paired by prompt and seed. \mbox{$+$ HaMeR} adds the hand target.}
\label{fig:region-hand-samples}}

\iflatexml
\begin{figure}\regionFaceFigure\end{figure}
\begin{figure}\regionHandFigure\end{figure}
\begin{table}\centering\regionFaceCaption\regionFaceTable\end{table}
\begin{table}\centering\regionHandCaption\regionHandTable\end{table}
\else
\smallskip

\setlength{\regionFaceTileWidth}{\dimexpr(0.635\linewidth-10pt)/6\relax}
\noindent\begin{minipage}[t]{0.635\linewidth}
\vspace{0pt}\regionFaceFigure
\end{minipage}\hfill\begin{minipage}[t]{0.35\linewidth}
\vspace{0pt}\regionHandFigure
\end{minipage}\par\medskip

\noindent\begin{minipage}{\linewidth}
\noindent\begin{minipage}[t]{0.440\linewidth}
\regionFaceCaption
\end{minipage}\hfill\begin{minipage}[t]{0.529\linewidth}
\regionHandCaption
\end{minipage}\par
\nointerlineskip
\noindent\begin{minipage}[t]{0.440\linewidth}
\vspace{0pt}\regionFaceTable
\end{minipage}\hfill\begin{minipage}[t]{0.529\linewidth}
\vspace{0pt}\regionHandTable
\end{minipage}
\end{minipage}\par\medskip
\fi

\noindent\regionTrainingAndEvaluation

\noindent\textbf{Results.} \regionFaceResults
\regionHandResults

\medskip
\subsection{Text to video}
\iflatexml\label{sec:video-wan-transfer}\fi\label{sec:video}
\textbf{Setup.}
The 160-channel \method{} widens the VAE of Wan2.2~\citep{wan2025wan} (48 channels) with our recipe
($\sigma=0.1$) and the two targets of \cref{sec:targets}; we train it on video clips
($192\times336$) and CC12M images, the latter in a quarter of the steps.
We train all video generators from scratch on the same 20M five-second clips
(\cref{sec:testbed,tab:video-zoo}). We evaluate reconstruction on UCF-101~\citep{ucf101} and
text-to-video on full VBench~\citep{huang2024vbench}, VBench-2.0~\citep{zheng2025vbench20advancingvideogeneration},
VideoAlign~\citep{NEURIPS2025_76227feb}, and VideoPhy-2~\citep{ICLR2026_c02f6a1d}, averaged over three checkpoints up to
480k steps. \textcolor{citecolor}{Table~S4} gives the VAE and generator training settings. More evaluation details are in~\supp.
\iflatexml
\begin{figure}\centering
\includegraphics[width=1\linewidth]{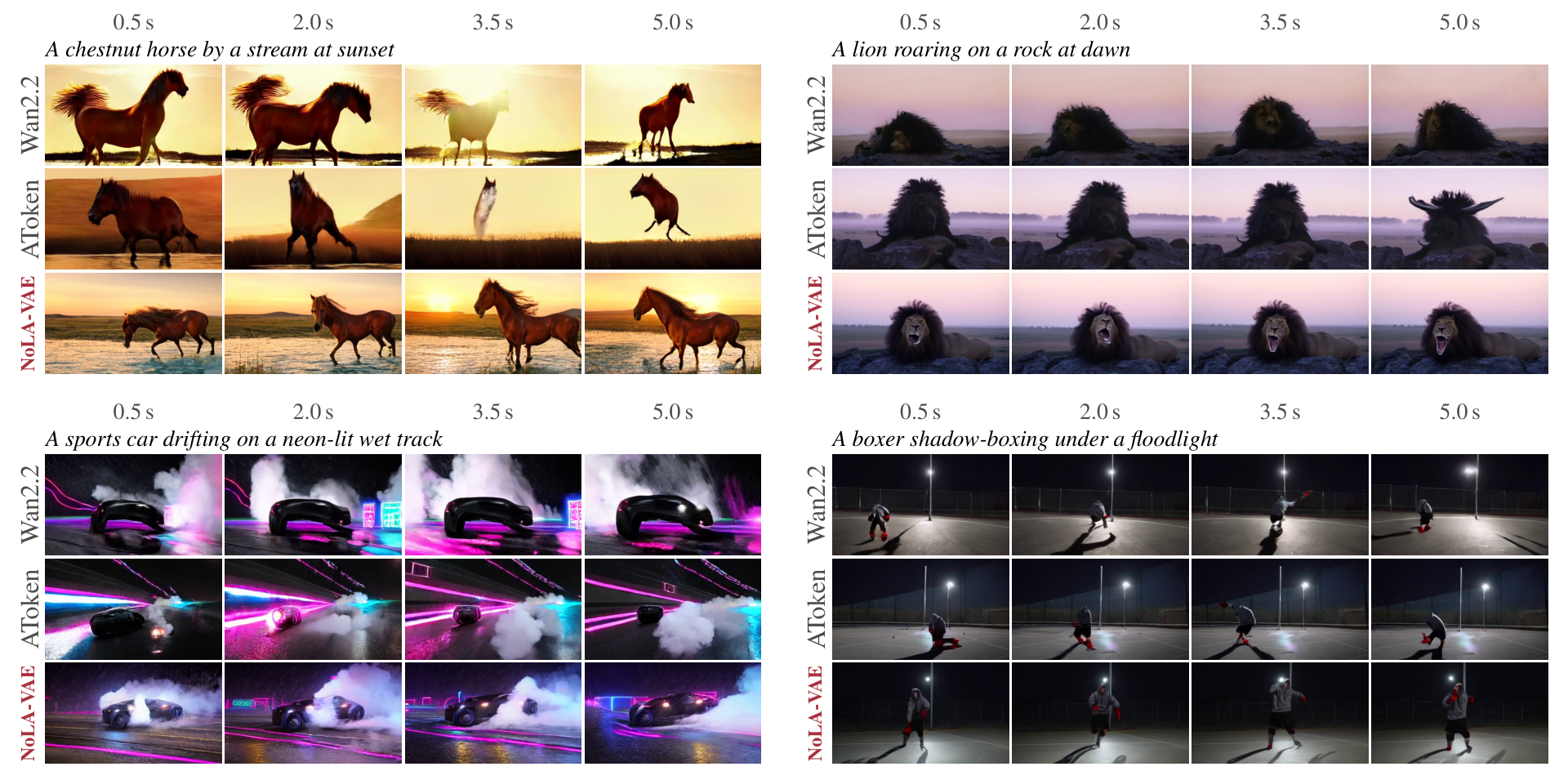}
\else
\newsavebox{\videoSamplesPlate}
\begin{lrbox}{\videoSamplesPlate}
\begin{minipage}{\linewidth}
\captionsetup{type=figure,font=footnotesize,skip=3pt}
\centering
\methodgraphic{\linewidth}{figures/fig15.pdf}
\fi
\caption{\textbf{Text-to-video samples.} Within each block, Wan2.2, AToken, and \method{} use the same prompt,
seed, and sampler. We use the 96-channel \method{} for the horse and the 160-channel variant fine-tuned on
81-frame clips for the other examples.}
\label{fig:video-samples}
\iflatexml
\end{figure}
\begin{table}\centering
\else
\end{minipage}
\end{lrbox}
\clearpage
\enlargethispage{4pt}
\noindent\begin{minipage}{\linewidth}
\captionsetup{type=table,position=top,font=footnotesize,skip=4pt}
\fi
\caption{\textbf{Video VAE comparison.} UCF-101~\citep{ucf101} reconstruction and text-to-video generation (setup in~\supp).
Latent as in \cref{tab:main}; t$T$: $T\times$ temporal downsampling. Overall: each benchmark's official aggregate;
VBench~\citep{huang2024vbench}: (4\,Quality $+$ Semantic)/5; VideoAlign~\citep{NEURIPS2025_76227feb}: VQ $+$ MQ $+$ TA (visual/motion quality, text alignment);
VideoPhy-2~\citep{ICLR2026_c02f6a1d}: joint score. $^\dagger$Training recipe is confidential.
Bold and underlined mark the best and second-best entries per column.}
\label{tab:video-zoo}
\iflatexml
\else
\centering
\footnotesize
\setlength{\tabcolsep}{1.64pt}
\renewcommand{\arraystretch}{1.22}
\begin{adjustbox}{width=\linewidth}
\fi
\begin{tabular}{llc*{13}{c}}
\toprule
 & & & \multicolumn{4}{c}{\grouphead{Reconstruction}} & \multicolumn{3}{c}{\grouphead{VBench}} & \multicolumn{4}{c}{\grouphead{VideoAlign}} & \multicolumn{1}{c}{\grouphead{VBench-2.0}} & \multicolumn{1}{c}{\grouphead{VideoPhy-2}} \\
\cmidrule(lr){4-7}\cmidrule(lr){8-10}\cmidrule(lr){11-14}\cmidrule(lr){15-15}\cmidrule(l){16-16}
VAE & Latent & $C$ & PSNR\mup & SSIM\mup & LPIPS\mdown & rFVD\mdown & Qual.\mup & Sem.\mup & Overall\mup & VQ\mup & MQ\mup & TA\mup & Overall\mup & Overall\mup & Overall\mup \\
\midrule
MiniMax-H3 & f16t4c24p1 & 24 & 31.70 & 0.917 & 0.101 & 17.8 & 79.6 & 65.3 & 76.8 & $-$1.33 & $-$0.71 & $-$0.25 & $-$2.29 & 47.1 & 8.5 \\
\rowcolor{paperstripe} HyVideo 1.5~\citep{wu2025hunyuanvideo} & f16t4c32p1 & 32 & 34.34 & 0.944 & 0.083 & 14.6 & 80.1 & 62.0 & 76.5 & $-$1.39 & $-$0.60 & $-$0.45 & $-$2.44 & 45.1 & 8.1 \\
Wan2.2$^\dagger$~\citep{wan2025wan} & f16t4c48p1 & 48 & 35.05 & 0.953 & \underline{0.049} & 6.4 & \underline{80.3} & 62.6 & 76.8 & $-$1.29 & $-$0.57 & $-$0.36 & $-$2.23 & 46.4 & \underline{9.1} \\
\rowcolor{paperstripe} OmniVAE~\citep{zhan2026omnivae} & f16t4c48p1 & 48 & \underline{35.88} & 0.956 & 0.067 & 5.7 & 80.2 & 64.2 & 77.0 & $-$1.42 & $-$0.67 & $-$0.31 & $-$2.39 & 46.7 & 8.0 \\
AToken~\citep{lu2025atoken} & f16t4c48p1 & 48 & 33.68 & 0.942 & 0.071 & 10.9 & \underline{80.3} & \underline{65.9} & \underline{77.4} & \underline{$-$1.27} & \textbf{$-$0.44} & \underline{$-$0.24} & \underline{$-$1.95} & \underline{47.2} & 8.6 \\
\rowcolor{paperstripe} CogVideoX~\citep{cogvideox} & f8t4c16p2 & 64 & 35.24 & 0.952 & 0.060 & 7.4 & 80.0 & 63.9 & 76.8 & $-$1.42 & $-$0.62 & $-$0.39 & $-$2.43 & 45.4 & 7.8 \\
Cosmos~\citep{nvidia2025cosmosworldfoundationmodel} & f8t4c16p2 & 64 & 35.78 & \underline{0.958} & 0.053 & 9.0 & 79.2 & 64.6 & 76.2 & $-$1.40 & $-$0.61 & $-$0.34 & $-$2.36 & 46.2 & 7.8 \\
\rowcolor{paperstripe} Wan2.1~\citep{wan2025wan} & f8t4c16p2 & 64 & 34.71 & 0.950 & 0.052 & \textbf{3.8} & 79.7 & 60.7 & 75.9 & $-$1.34 & \underline{$-$0.55} & $-$0.52 & $-$2.41 & 46.1 & 8.0 \\
KVAE-3D~\citep{shutkin2026kvaefamilytokenizersmultimodal} & f16t4c64p1 & 64 & 35.59 & 0.955 & 0.059 & \underline{5.1} & 79.7 & 62.6 & 76.3 & $-$1.38 & $-$0.58 & $-$0.41 & $-$2.36 & 46.4 & 6.4 \\
\midrule
\oursrow \method{} & f16t4c160p1 & 160 & \textbf{36.06} & \textbf{0.966} & \textbf{0.036} & 5.2 & \textbf{80.8} & \textbf{70.6} & \textbf{78.7} & \textbf{$-$1.18} & \textbf{$-$0.44} & \textbf{0.06} & \textbf{$-$1.56} & \textbf{48.5} & \textbf{11.7} \\
\bottomrule
\end{tabular}
\iflatexml
\end{table}
\begin{figure}\centering
\includegraphics[width=1\linewidth]{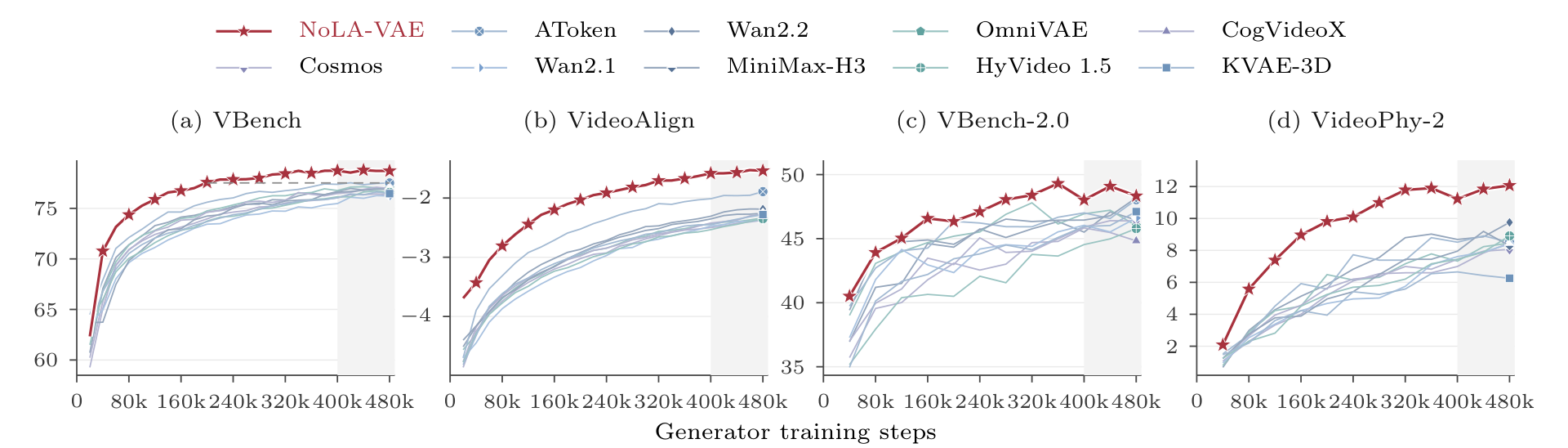}
\else
\end{adjustbox}
\end{minipage}\par
\begin{minipage}{\linewidth}
\captionsetup{type=figure,position=bottom,font=footnotesize,skip=3pt}
\centering
\input{figures/fig16}
\fi
\caption{\textbf{Text-to-video generation during training.} The 0.66B generators train on the VAEs in
\cref{tab:video-zoo}. Shading marks the averaged generator checkpoints.
In (a), \method{} exceeds AToken's 480k VBench score (77.52) from 200k steps on.}
\label{fig:conv-video}
\iflatexml
\end{figure}
\else
\end{minipage}\par
\noindent\usebox{\videoSamplesPlate}\par
\fi

\iflatexml
\else
\Needspace{4\baselineskip}
\fi
\noindent\textbf{Results.}
With \method{}, the generator leads on all four benchmarks (VBench 78.7, VideoAlign $-1.56$, VBench-2.0 48.5, and
VideoPhy-2 11.7 against at best 77.4, $-1.95$, 47.2, and 9.1). \method{} has the best PSNR (36.06~dB),
SSIM, and LPIPS, with rFVD 5.2 (\cref{tab:video-zoo}). On VBench, \method{} leads at every
checkpoint from 40k steps (\cref{fig:conv-video}). In \cref{fig:video-samples}, subjects remain recognizable across frames with \method{}.
Baselines sometimes crop, obscure, or deform them.

\iflatexml
\else
\FloatBarrier
\fi

\iflatexml
\else
\Needspace{9\baselineskip}
\fi
\iflatexml
\else
\noindent\begin{minipage}[t]{0.494\linewidth}
\fi
\iflatexml
\vspace{0pt}\noindent\textbf{Extension to a larger, architecturally distinct \mbox{generator.}}
\else
\vspace{0pt}\noindent\phantomsection\label{sec:video-wan-transfer}\textbf{Extension to a larger, architecturally distinct \mbox{generator.}}
\fi
To test transfer, we train Wan2.1-T2V-1.3B~\citep{wan2025wan} from scratch under matched settings (\textcolor{citecolor}{Supp.~E.2}).
Its DiT blocks use text cross-attention, while our 0.66B generator's Qwen2.5 blocks process text and video jointly.
Given limited compute, we test only three VAEs (\cref{tab:video-wan-180k}) on a shorter schedule (180k vs.\ 480k steps).
With the wide DDT head (1.59B total), both \method{} variants outperform Wan2.2 on all four benchmarks at every checkpoint (\cref{fig:wan-transfer-curves}).\par\medskip
\iflatexml
\begin{table}\centering
\else
\centering
\captionsetup{type=table,position=top,font=footnotesize,justification=raggedright,skip=3pt}
\fi
\caption{\textbf{Wan2.1-T2V-1.3B with the wide DDT head at 180k steps.} EMA overall scores.}
\label{tab:video-wan-180k}
\iflatexml
\else
\centering
\scriptsize
\setlength{\tabcolsep}{3pt}
\renewcommand{\arraystretch}{1.25}
\begin{adjustbox}{width=\linewidth}
\fi
\begin{tabular}{lcccc}
\toprule
VAE & VBench\mup & VideoAlign\mup & VBench-2.0\mup & VideoPhy-2\mup \\
\midrule
Wan2.2 (48C) & 77.51 & $-$1.88 & 47.42 & 14.04 \\
\oursrow \method{} (48C) & \textbf{79.95} & \textbf{$-$1.20} & \textbf{50.94} & \textbf{17.88} \\
\oursrow \method{} (160C) & 79.52 & $-$1.27 & 50.74 & 17.60 \\
\bottomrule
\end{tabular}
\iflatexml
\end{table}
\begin{figure}\centering
\includegraphics[width=0.83\linewidth]{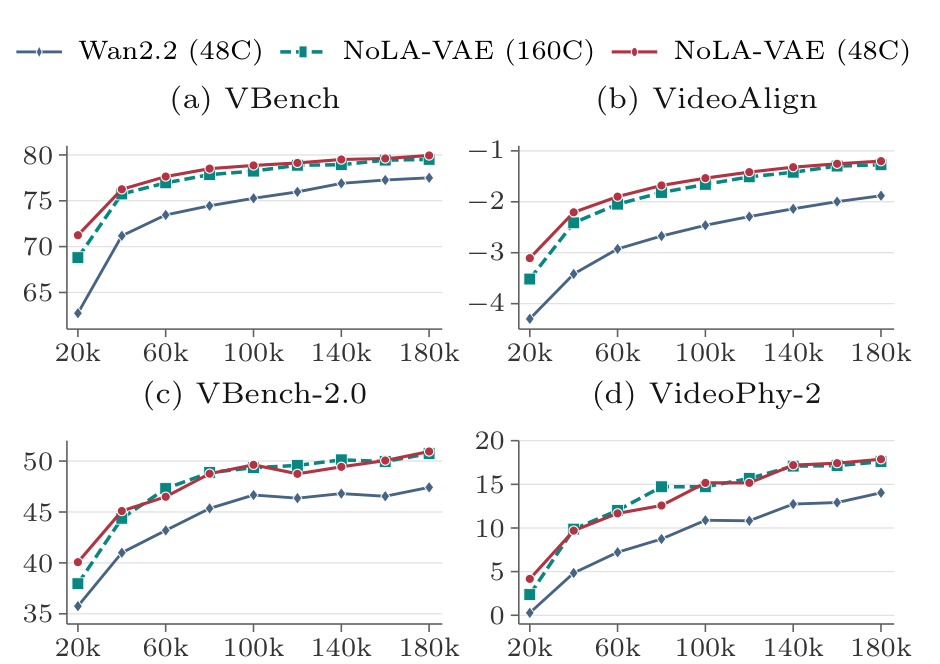}
\else
\end{adjustbox}
\end{minipage}\hfill\begin{minipage}[t]{0.482\linewidth}
\vspace{0pt}\captionsetup{type=figure,position=bottom,font=footnotesize,justification=raggedright,skip=3pt}
\centering
\begingroup
\definecolor{wanBase}{HTML}{486583}
\definecolor{wanNarrow}{HTML}{B23443}
\definecolor{wanWide}{HTML}{098781}
\def\wanFont{\rmfamily\fontsize{6.7}{7.3}\selectfont}
\def\wanTraces#1{\addplot[wanBase,mark=diamond*,mark size=1.5pt,line width=.72pt,mark options={solid,line width=.23pt,draw=white,fill=wanBase}] table[x=step,y=#1wan] {figures/wanEMA.dat};
  \addplot[wanWide,mark=square*,mark size=1.48pt,line width=.88pt,dash pattern=on 2.7pt off 1.25pt,mark options={solid,line width=.2pt,draw=white,fill=wanWide}] table[x=step,y=#1160] {figures/wanEMA.dat};
  \addplot[wanNarrow,mark=*,mark size=1.16pt,line width=.78pt,mark options={solid,line width=.28pt,draw=white,fill=wanNarrow}] table[x=step,y=#148] {figures/wanEMA.dat};}
\centering
\pgfplotslegendfromname{wan-transfer-key}\par
\vspace{1pt}\begin{tikzpicture}
\begin{groupplot}[
  group style={group size=2 by 2,horizontal sep=19.2pt,vertical sep=28pt},
  scale only axis,width=0.414\linewidth,height=46pt,
  axis lines=left,axis line style={black!62,line width=.4pt,-},
  tick style={black!62,line width=.4pt},major tick length=2pt,tick align=outside,
  tick label style={font=\wanFont,text=black!80,inner sep=1.3pt},
  ymajorgrids=true,grid style={black!11,line width=.32pt},
  title style={font=\rmfamily\fontsize{7.5}{8}\selectfont,text=black!92,inner sep=1.3pt},
  xmin=15,xmax=186,xtick={20,60,100,140,180},xticklabels={20k,60k,100k,140k,180k},
  clip mode=individual]
\nextgroupplot[title={(a) VBench},ymin=61,ymax=81,ytick={65,70,75,80},
 legend to name=wan-transfer-key,legend columns=3,legend cell align=left,legend image post style={xscale=0.67},
 legend style={draw=none,fill=none,inner sep=0pt,font=\wanFont,/tikz/column sep=1.7pt},
 legend entries={Wan2.2 (48C),\method{} (160C),\method{} (48C)}]
\wanTraces{vb}
\nextgroupplot[title={(b) VideoAlign},ymin=-4.5,ymax=-.9,ytick={-4,-3,-2,-1}]
\wanTraces{va}
\nextgroupplot[title={(c) VBench-2.0},ymin=34,ymax=52,ytick={35,40,45,50}]
\wanTraces{vbii}
\nextgroupplot[title={(d) VideoPhy-2},ymin=-1,ymax=20,ytick={0,5,10,15,20}]
\wanTraces{vp}
\end{groupplot}
\end{tikzpicture}\par
\endgroup
\fi
\caption{\textbf{Wan2.1-T2V-1.3B with the wide DDT head} (1.59B parameters in total). EMA scores every 20k steps.}
\label{fig:wan-transfer-curves}
\iflatexml
\end{figure}
\else
\end{minipage}\par\smallskip
\fi

\iflatexml
\else
\Needspace{16\baselineskip}
\fi
\subsection{Extension to speech}
\label{sec:speech}

\noindent\textbf{Setup.}
With the recipe, data, and schedule of Semantic-VAE~\citep{niu26_interspeech}, we train \method{} (noisy
alignment to WavLM-large~\citep{chen2022wavlm} features), our reproduction of Semantic-VAE (clean alignment), and a
reconstruction-only VAE, train F5-TTS Small~\citep{chen2025f5} on each with LibriTTS~\citep{zen19_interspeech},
and evaluate reconstruction and zero-shot TTS on LibriSpeech-PC~\citep{meister2023librispeech}, the latter by WER,
speaker similarity (SIM), and UTMOS~\citep{saeki2022utmos}. More training and evaluation details can be found
in~\supp.

\iflatexml
\begin{table}\centering
\else
\noindent\begin{minipage}{\linewidth}
\captionsetup{type=table,position=top,skip=5pt}
\fi
\caption{\textbf{Speech VAE comparison.} Reconstruction and zero-shot TTS on 1,127 LibriSpeech-PC~\citep{meister2023librispeech} test-clean utterances
(F5-TTS~\citep{chen2025f5} Small, 450k steps; WER in \%); guided: each VAE's tuned sampler (see~\supp). Bold,
underlined: best, second best.}
\label{tab:speech-final}
\iflatexml
\else
\centering
\scriptsize
\setlength{\tabcolsep}{6.2pt}
\renewcommand{\arraystretch}{1.14}
\begin{adjustbox}{width=\linewidth}
\fi
\begin{tabular}{lccccccccc}
\toprule
& \multicolumn{3}{c}{\grouphead{Reconstruction}} & \multicolumn{3}{c}{\grouphead{Without guidance}} & \multicolumn{3}{c}{\grouphead{With tuned guidance}} \\
\cmidrule(lr){2-4}\cmidrule(lr){5-7}\cmidrule(l){8-10}
VAE & PESQ\mup & STOI\mup & SIM\mup & WER\mdown & SIM\mup & UTMOS\mup & WER\mdown & SIM\mup & UTMOS\mup \\
\midrule
Recon.\ only & \textbf{4.20} & \underline{0.987} & \underline{0.978} & 10.53 & 0.447 & 3.90 & 2.42 & 0.635 & \underline{4.33} \\
Semantic-VAE & 3.94 & 0.982 & 0.974 & \underline{6.17} & \underline{0.468} & \underline{4.00} & \underline{2.41} & \underline{0.668} & \textbf{4.35} \\
\oursrow \method{} & \underline{4.19} & \textbf{0.988} & \textbf{0.982} & \textbf{4.78} & \textbf{0.526} & \textbf{4.18} & \textbf{2.22} & \textbf{0.672} & 4.22 \\
\bottomrule
\end{tabular}
\iflatexml
\end{table}
\else
\end{adjustbox}
\end{minipage}\par\medskip

\noindent\begin{minipage}[t]{0.496\linewidth}
\fi
\vspace{0pt}\noindent\textbf{Results.}
Without guidance, \method{} (4.78\%) beats Semantic-VAE (6.17\%) and the
reconstruction-only VAE (10.53\%) on WER and has the highest SIM and UTMOS, while reconstructing as well as the
latter (\cref{tab:speech-final}). On the tuning set, its TTS model has the lowest WER and highest SIM at every
evaluated checkpoint (\cref{fig:speech}). With guidance tuned per VAE, \method{}
still has the lowest WER (2.22\% against at best 2.41\%) and the highest SIM, and trails only slightly on UTMOS
(4.22 against at best 4.35). UTMOS is a learned naturalness predictor whose agreement with human ratings of recent zero-shot TTS
systems is at most moderate~\citep{ICLR2026_31888563}, whereas WER and SIM are the main objective metrics~\citep{chen2025f5}.
\iflatexml
\begin{figure}\centering
\includegraphics[width=0.75\linewidth]{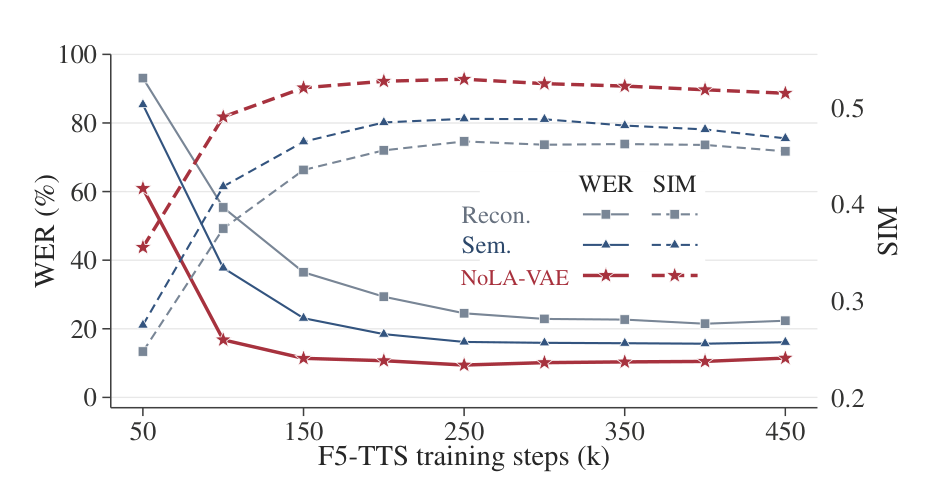}
\else
\end{minipage}\hfill\begin{minipage}[t]{0.475\linewidth}
\vspace{0pt}\captionsetup{type=figure,font=footnotesize,justification=raggedright,skip=3pt}
\centering
\methodgraphic{\linewidth}{figures/fig18.pdf}
\fi
\caption{\textbf{Speech training curves}, unguided (temperature 1), on the 400 test-clean utterances used for tuning;
WER without the 100\% cutoff. Solid: WER, left axis; dashed: speaker similarity, right axis; one color
per VAE (Recon.: reconstruction only; Sem.: Semantic-VAE, our reproduction).}
\label{fig:speech}
\iflatexml
\end{figure}
\else
\end{minipage}\par
\fi

\section{Ablation studies}
\label{sec:ablation}
\iflatexml\label{sec:abl-teacher}\fi\label{sec:analysis}

\leavevmode \ifXeTeX\enlargethispage{12pt}\fi Unless stated otherwise, ablations use DINOv2-B as the target, whose small size suits
fast ablation, and are run on images, also for speed; for videos, we ablate only the targets (\cref{sec:targets}).
\Cref{tab:m-align,tab:m-sampling,tab:m-caption,tab:m-constraint} each change one design at a time, in the full recipe
or a smaller ablation setting. \supp{} gives the details and further ablations, such as the encoder architecture.

\iflatexml
\begin{table}\centering
\else
\noindent\begin{minipage}{\linewidth}
\begin{minipage}[t]{0.484\linewidth}
\vspace{0pt}\captionsetup{type=table,position=top,font=footnotesize,justification=raggedright,skip=4pt}
\fi
\caption{\textbf{Toward the reconstruction--diffusability frontier.}
From reconstruction only to \method{}, each numbered row changes one design choice relative to the
preceding numbered row. Rows 2a--4 use a 7-block denoiser. Gray rows show side ablations.}
\label{tab:roadmap}
\iflatexml
\newcommand{\rmctl}[1]{\textcolor{black!62}{#1}}
\else
\centering
\normalsize
\setlength{\tabcolsep}{2.15pt}
\renewcommand{\arraystretch}{1.005}
\setlength{\aboverulesep}{0.7pt}\setlength{\belowrulesep}{1.4pt}\newcommand{\rmctl}[1]{\textcolor{black!62}{#1}}
\begin{adjustbox}{width=\linewidth}
\fi
\begin{tabular}{clcccccc}
\toprule
& & \multicolumn{2}{c}{Recon.} & \multicolumn{2}{c}{Text-to-image} & \multicolumn{2}{c}{Editing} \\
\cmidrule(lr){3-4}\cmidrule(lr){5-6}\cmidrule(l){7-8}
& Change & rFID\mdown & PSNR\mup & QIB\mup & GenEval\mup & RR\mup & ER\mup \\
\midrule
1 & Recon.\ only (128 ch., KL) & 0.136 & 32.85 & 20.24 & 77.1 & 40.8 & 21.7 \\
 & \rmctl{\;$\hookrightarrow$ VA-VAE-style align.} & \rmctl{0.185} & \rmctl{31.14} & \rmctl{21.66} & \rmctl{78.9} & \rmctl{50.5} & \rmctl{48.1} \\
2a & $+$ noisy align., null caption & 0.170 & 32.45 & 22.78 & 81.8 & 47.0 & 45.2 \\
2b & $+$ caption & 0.153 & 32.51 & 23.16 & 82.0 & 48.8 & 47.8 \\
3 & logit-normal $\to$ uniform $t$ & 0.154 & 32.54 & 25.41 & 84.8 & 50.8 & 53.7 \\
 & \rmctl{\;$\hookrightarrow$ without SNR norm.} & \rmctl{0.128} & \rmctl{31.94} & \rmctl{25.10} & \rmctl{84.1} & \rmctl{50.0} & \rmctl{51.9} \\
4 & KL $\to$ equal capacity, $\sigma=0.1$ & 0.174 & 32.65 & 25.66 & 84.8 & 51.8 & 53.7 \\
5 & denoiser depth 7 $\to$ 12 & 0.167 & 32.76 & 26.34 & 83.5 & 51.0 & 50.7 \\
6 & $\sigma=0.1\to0.15$ & 0.235 & 32.05 & 26.00 & 85.5 & 51.2 & 54.9 \\
\oursrow 7 & 128 $\to$ 160 ch.\ (\method{}) & 0.215 & 33.12 & 26.31 & 84.1 & 52.4 & 56.3 \\
 & \rmctl{\;$\hookrightarrow$ change to KL} & \rmctl{0.152} & \rmctl{33.43} & \rmctl{25.35} & \rmctl{83.6} & \rmctl{51.0} & \rmctl{52.3} \\
 & \rmctl{\;$\hookrightarrow$ 12 $\to$ 16 blocks} & \rmctl{0.209} & \rmctl{33.22} & \rmctl{25.89} & \rmctl{83.8} & \rmctl{50.0} & \rmctl{47.7} \\
 & \rmctl{\;$\hookrightarrow$ 12 $\to$ 7 blocks} & \rmctl{0.238} & \rmctl{33.00} & \rmctl{25.33} & \rmctl{85.0} & \rmctl{50.7} & \rmctl{51.6} \\
 & \rmctl{\;$\hookrightarrow$ 12 $\to$ 4 blocks} & \rmctl{0.257} & \rmctl{32.90} & \rmctl{24.75} & \rmctl{84.5} & \rmctl{52.0} & \rmctl{51.0} \\
\oursrow 8 & DINOv2-B $\to$ SigLIP2 (\method{}) & 0.233 & 32.83 & 26.37 & 84.4 & 53.0 & 58.4 \\
\bottomrule
\end{tabular}
\iflatexml
\end{table}
\begin{table}\centering
\else
\end{adjustbox}
\end{minipage}\hfill\begin{minipage}[t]{0.484\linewidth}
\vspace{0pt}\captionsetup{type=table,position=top,font=footnotesize,justification=raggedright,skip=4pt}
\fi
\caption{\textbf{Noisy alignment and SNR normalization.}
DINOv2-B throughout. \emph{Recon.\ only} omits semantic loss. To align clean latents, \emph{VA-VAE-style} uses VA-VAE's projector design~\citep{yao2025vavae}. At $t=0$, we use the denoiser. The extra decoder reconstructs from noisy latents. \method{} leads on QIB and editing.}
\label{tab:m-align}
\iflatexml
\newcommand{\ablStrut}{}
\else
\centering
\normalsize
\setlength{\tabcolsep}{2.05pt}
\renewcommand{\arraystretch}{0.93}
\newcommand{\ablStrut}{\rule[-5.45pt]{0pt}{17.96pt}}
\setlength{\aboverulesep}{0.7pt}\setlength{\belowrulesep}{1.4pt}\begin{adjustbox}{width=\linewidth}
\fi
\begin{tabular}{lcccccccc}
\toprule
& \multicolumn{4}{c}{Reconstruction} & \multicolumn{2}{c}{Text-to-image} & \multicolumn{2}{c}{Editing} \\
\cmidrule(lr){2-5}\cmidrule(lr){6-7}\cmidrule(l){8-9}
Semantic loss & rFID\mdown & PSNR\mup & SSIM\mup & LPIPS\mdown & QIB\mup & GenEval\mup & RR\mup & ER\mup \\
\midrule
\multicolumn{9}{l}{\ablStrut\textit{Noisy vs.\ clean}} \\
\ablStrut Recon.\ only & 0.143 & \textbf{34.65} & \textbf{0.946} & \textbf{0.022} & 22.19 & 79.4 & 42.9 & 26.2 \\
\ablStrut VA-VAE-style & 0.397 & 31.29 & 0.904 & 0.047 & 21.92 & 78.6 & 48.7 & 43.0 \\
\ablStrut \method{}, $t{=}0$ & \textbf{0.138} & 33.86 & 0.938 & 0.026 & 24.53 & 81.4 & 50.1 & 46.9 \\
\ablStrut \method{} $+$ dec. & 0.204 & 33.14 & 0.930 & 0.031 & 25.63 & \textbf{84.8} & 52.2 & 54.8 \\
\oursrow \ablStrut \method{} & 0.215 & 33.12 & 0.931 & 0.031 & \textbf{26.31} & 84.1 & \textbf{52.4} & \textbf{56.3} \\
\midrule
\multicolumn{9}{l}{\ablStrut\textit{SNR normalization}} \\
\ablStrut w/o SNR norm. & \textbf{0.163} & 32.35 & 0.920 & 0.036 & 25.45 & 83.5 & 51.0 & 52.5 \\
\oursrow \ablStrut \method{} & 0.215 & \textbf{33.12} & \textbf{0.931} & \textbf{0.031} & \textbf{26.31} & \textbf{84.1} & \textbf{52.4} & \textbf{56.3} \\
\bottomrule
\end{tabular}
\iflatexml
\end{table}
\else
\end{adjustbox}
\end{minipage}
\end{minipage}\par\medskip
\fi

\newcommand{\ablCapSeven}{\textbf{Uniform noise sampling}. LN, U: logit-normal, uniform, then a shift ($\sqrt{10}$: the generator's, $\sqrt{C/16}$ with $C{=}160$ channels). \method{} uses U without a shift.
$t{=}0$: clean latent (low noise); $t{=}1$: pure noise.}
\newcommand{\ablCapEight}{\textbf{Caption conditioning} (\cmark) or null caption (\xmark). The caption raises QIB in
all four pairs. Top: KL, $C{=}128$ channels; bottom: \method{}, $C{=}160$. Samplers as in \cref{tab:m-sampling}; LN shift $\sqrt{C/16}$.}
\newcommand{\ablCapNine}{\textbf{Equal-capacity constraint.} Ablation setting with KL replaced (KL: \cref{tab:roadmap}, row 3). \method{} clips at $\pm1$ and adds fixed noise ${\sigma=0.1}$.}
\newcommand{\ablCapTen}{\textbf{Target choice.} T2I, GE, W, Ex., TE: text-to-image,
GenEval, Words, Exact, TextEdit (\cref{tab:main}). Bottom: 160-ch.\ video VAEs (generators 360k);
VB, VA, VB2, VP2: VBench, VideoAlign, VBench-2.0, VideoPhy-2 (\cref{tab:video-zoo}). klein: FLUX.2~\citep{flux-2-2025}.}
\newcommand{\ablBodySeven}{\toprule
& \multicolumn{2}{c}{Share of $t$} & \multicolumn{4}{c}{Reconstruction} & \multicolumn{2}{c}{Text-to-image} & \multicolumn{2}{c}{Editing} \\
\cmidrule(lr){2-3}\cmidrule(lr){4-7}\cmidrule(lr){8-9}\cmidrule(l){10-11}
Sampler & $t{<}0.2$ & $t{>}0.8$ & rFID\mdown & PSNR\mup & SSIM\mup & LPIPS\mdown & QIB\mup & GenEval\mup & RR\mup & ER\mup \\
\midrule
LN, $\sqrt{10}$ & 0.6\% & 40.7\% & 0.335 & 32.85 & 0.928 & 0.035 & 25.40 & 84.0 & 49.6 & 50.5 \\
U, $\sqrt{10}$ & 7.3\% & 44.2\% & 0.278 & 33.14 & 0.931 & 0.032 & 25.18 & 83.0 & 50.3 & 54.7 \\
U, $1/\sqrt{10}$ & 44.2\% & 7.3\% & \textbf{0.170} & \textbf{33.38} & \textbf{0.933} & \textbf{0.029} & 25.94 & \textbf{84.1} & 52.3 & 53.1 \\
\oursrow U, no shift & 20.0\% & 20.0\% & 0.215 & 33.12 & 0.931 & 0.031 & \textbf{26.31} & \textbf{84.1} & \textbf{52.4} & \textbf{56.3} \\
\bottomrule}
\iflatexml
\newcommand{\ablGroup}[1]{\textit{#1}}
\else
\newcommand{\ablGroup}[1]{\rotatebox[origin=c]{90}{\textit{#1}}}
\fi
\newcommand{\ablBodyEight}{\toprule
& & \multicolumn{4}{c}{Reconstruction} & \multicolumn{2}{c}{Text-to-image} & \multicolumn{2}{c}{Editing} \\
\cmidrule(lr){3-6}\cmidrule(lr){7-8}\cmidrule(l){9-10}
Sampler & Caption & rFID\mdown & PSNR\mup & SSIM\mup & LPIPS\mdown & QIB\mup & GenEval\mup & RR\mup & ER\mup \\
\midrule
LN, $\sqrt{8}$ & \xmark & 0.170 & 32.45 & \textbf{0.915} & 0.038 & 22.78 & 81.8 & 47.0 & 45.2 \\
& \cmark & \textbf{0.153} & \textbf{32.51} & 0.914 & \textbf{0.037} & \textbf{23.16} & \textbf{82.0} & \textbf{48.8} & \textbf{47.8} \\
U & \xmark & 0.172 & \textbf{32.65} & \textbf{0.917} & \textbf{0.036} & 24.93 & 83.8 & 50.4 & \textbf{54.0} \\
 & \cmark & \textbf{0.154} & 32.54 & 0.915 & \textbf{0.036} & \textbf{25.41} & \textbf{84.8} & \textbf{50.8} & 53.7 \\
\midrule
LN, $\sqrt{10}$ & \xmark & 0.438 & 32.34 & 0.922 & 0.040 & 24.29 & 83.6 & 49.4 & 47.7 \\
& \cmark & \textbf{0.335} & \textbf{32.85} & \textbf{0.928} & \textbf{0.035} & \textbf{25.40} & \textbf{84.0} & \textbf{49.6} & \textbf{50.5} \\
U & \xmark & 0.249 & 32.78 & 0.927 & 0.034 & 25.72 & \textbf{84.7} & 52.2 & 51.8 \\
\oursrow & \cmark{} (\method{}) & \textbf{0.215} & \textbf{33.12} & \textbf{0.931} & \textbf{0.031} & \textbf{26.31} & 84.1 & \textbf{52.4} & \textbf{56.3} \\
\bottomrule}
\newcommand{\ablBodyNine}{\toprule
& \multicolumn{4}{c}{Reconstruction} & \multicolumn{2}{c}{Text-to-image} & \multicolumn{2}{c}{Editing} \\
\cmidrule(lr){2-5}\cmidrule(lr){6-7}\cmidrule(l){8-9}
Constraint & rFID\mdown & PSNR\mup & SSIM\mup & LPIPS\mdown & QIB\mup & GenEval\mup & RR\mup & ER\mup \\
\midrule
None & \textbf{0.069} & \textbf{34.20} & \textbf{0.938} & \textbf{0.026} & 22.02 & 81.3 & 42.7 & 32.7 \\
Clip $\pm1$ & 0.076 & 33.74 & 0.930 & 0.028 & 23.55 & 82.3 & 46.5 & 39.8 \\
\oursrow Clip $+$ noise & 0.174 & 32.65 & 0.921 & 0.034 & \textbf{25.66} & \textbf{84.8} & \textbf{51.8} & \textbf{53.7} \\
\bottomrule}
\newcommand{\ablTablesTen}{%
\iflatexml
\begin{tabular}{l*{11}{c}}
\else
\setlength{\tabcolsep}{1.25pt}\begin{adjustbox}{max width=\linewidth}
\begin{tabular}{l<{\hspace{1.35pt}}ccccccccccc}
\fi
\toprule
& \multicolumn{4}{c}{Recon.} & \multicolumn{2}{c}{T2I} & \multicolumn{2}{c}{Edit} & \multicolumn{3}{c}{Text} \\
\cmidrule(lr){2-5}\cmidrule(lr){6-7}\cmidrule(lr){8-9}\cmidrule(l){10-12}
Teacher & rFID\mdown & PSNR\mup & SSIM\mup & LPIPS\mdown & QIB\mup & GE\mup & RR\mup & ER\mup & W\mup & Ex.\mup & TE\mup \\
\midrule
 DINOv2-B & 0.215 & 33.12 & 0.931 & 0.031 & 26.31 & 84.1 & 52.4 & 56.3 & 35.9 & 15.1 & 45.7 \\
DINOv3-B & \textbf{0.191} & \textbf{33.47} & \textbf{0.935} & \textbf{0.028} & 25.93 & 83.9 & 51.4 & 52.8 & 46.9 & 22.2 & 49.4 \\
C-RADIOv4 & 0.214 & 33.23 & 0.932 & 0.030 & 26.03 & \textbf{85.3} & 52.3 & 56.0 & \textbf{72.8} & \textbf{50.3} & 57.1 \\
klein (block 12) & 0.248 & 33.16 & 0.931 & 0.031 & 25.71 & 84.5 & 49.6 & 46.5 & 48.7 & 25.0 & 52.3 \\
\oursrow SigLIP2 (\method{}) & 0.233 & 32.83 & 0.928 & 0.032 & \textbf{26.37} & 84.4 & \textbf{53.0} & \textbf{58.4} & 65.8 & 46.5 & \textbf{58.3} \\
\end{tabular}
\iflatexml
\par\begin{tabular}{l*{8}{c}}
\else
\end{adjustbox}\par\nointerlineskip
\begin{adjustbox}{max width=\linewidth}
\begin{tabular}{l*{8}{>{\hspace{0.995pt}}c<{\hspace{0.995pt}}}}
\fi
\midrule
& \multicolumn{4}{c}{Recon.} & \multicolumn{4}{c}{Overall} \\
\cmidrule(lr){2-5}\cmidrule(l){6-9}
Teacher & PSNR\mup & SSIM\mup & LPIPS\mdown & rFVD\mdown & VB\mup & VA\mup & VB2\mup & VP2\mup \\
\midrule
Recon.\ only & \textbf{36.83} & \textbf{0.969} & \textbf{0.034} & \textbf{3.8} & 77.2 & $-$2.16 & 47.5 & 8.9 \\
DINOv2 (images) & 36.24 & 0.966 & 0.037 & 3.9 & 77.6 & $-$1.88 & 47.6 & 9.5 \\
\oursrow DINOv2 $+$ DiT (\method{}) & 36.06 & 0.966 & 0.036 & 5.2 & \textbf{78.5} & \textbf{$-$1.67} & \textbf{49.3} & \textbf{11.9} \\
\bottomrule
\end{tabular}
\iflatexml\else\end{adjustbox}\fi}

\newcommand{\ablCapEleven}{\textbf{Comparison with REPA-E.} The released
VA-VAE and REPA-E's e2e VA-VAE (REPA-E) against their architecture (32 ch.) trained from scratch with the \method{} recipe
($\sigma=0.1$).}
\newcommand{\ablBodyEleven}{\toprule
& \multicolumn{4}{c}{Reconstruction} & \multicolumn{2}{c}{Text-to-image} & \multicolumn{2}{c}{Editing} \\
\cmidrule(lr){2-5}\cmidrule(lr){6-7}\cmidrule(l){8-9}
VAE & rFID\mdown & PSNR\mup & SSIM\mup & LPIPS\mdown & QIB\mup & GenEval\mup & RR\mup & ER\mup \\
\midrule
VA-VAE & 0.288 & 26.26 & 0.762 & 0.105 & 23.11 & 81.4 & 44.3 & 39.7 \\
REPA-E & \textbf{0.278} & 26.43 & 0.758 & 0.114 & 22.90 & 82.2 & 47.6 & 48.0 \\
\oursrow \method{} & 0.311 & \textbf{26.45} & \textbf{0.763} & \textbf{0.101} & \textbf{25.08} & \textbf{85.1} & \textbf{51.8} & \textbf{54.1} \\
\bottomrule}

\iflatexml
\begin{table}\centering
\caption{\ablCapSeven}
\label{tab:m-sampling}
\begin{tabular}{l*{10}{c}}
\ablBodySeven
\end{tabular}
\end{table}
\begin{table}\centering
\caption{\ablCapEight}
\label{tab:m-caption}
\begin{tabular}{l*{9}{c}}
\ablBodyEight
\end{tabular}
\end{table}
\begin{table}\centering
\caption{\ablCapNine}
\label{tab:m-constraint}
\begin{tabular}{l*{8}{c}}
\ablBodyNine
\end{tabular}
\end{table}
\begin{table}\centering
\caption{\ablCapTen}
\label{tab:teacher}
\ablTablesTen
\end{table}
\begin{table}\centering
\caption{\ablCapEleven}
\label{tab:vavae}
\begin{tabular}{l*{8}{c}}
\ablBodyEleven
\end{tabular}
\end{table}
\else
\newsavebox{\ablBoxA}\newsavebox{\ablBoxB}\newsavebox{\ablBoxC}\newsavebox{\ablBoxD}\newsavebox{\ablBoxE}
\newlength{\ablHeightL}\newlength{\ablHeightR}
\suppressfloats[t]
\begin{table*}[t]
\centering
\captionsetup{position=top,font=footnotesize,justification=raggedright,skip=6pt}
\normalsize
\renewcommand{\arraystretch}{1.44}\setlength{\aboverulesep}{1.5pt}\setlength{\belowrulesep}{1.9pt}\sbox{\ablBoxA}{\begin{minipage}[t]{0.484\textwidth}\vspace{0pt}\centering
\caption{\ablCapSeven}
\label{tab:m-sampling}\renewcommand{\arraystretch}{1.48}
\setlength{\tabcolsep}{1.42pt}\begin{adjustbox}{max width=\linewidth}
\begin{tabular}{lcccccccccc}
\ablBodySeven
\end{tabular}
\end{adjustbox}
\end{minipage}}\sbox{\ablBoxB}{\begin{minipage}[t]{0.484\textwidth}\vspace{0pt}\centering
\caption{\ablCapEight}
\label{tab:m-caption}
\setlength{\tabcolsep}{1.5pt}\begin{adjustbox}{max width=\linewidth}
\begin{tabular}{l*{9}{>{\hspace{0.50pt}}c<{\hspace{0.50pt}}}}
\ablBodyEight
\end{tabular}
\end{adjustbox}
\end{minipage}}\sbox{\ablBoxC}{\begin{minipage}[t]{0.484\textwidth}\vspace{0pt}\centering
\caption{\ablCapNine}
\label{tab:m-constraint}\renewcommand{\arraystretch}{1.45}
\setlength{\tabcolsep}{1.25pt}\begin{adjustbox}{max width=\linewidth}
\begin{tabular}{l*{8}{>{\hspace{3.15pt}}c<{\hspace{3.15pt}}}}
\ablBodyNine
\end{tabular}
\end{adjustbox}
\end{minipage}}\sbox{\ablBoxD}{\begin{minipage}[t]{0.484\textwidth}\vspace{0pt}\centering
\caption{\ablCapTen}
\label{tab:teacher}
\ablTablesTen
\end{minipage}}\sbox{\ablBoxE}{\begin{minipage}[t]{0.484\textwidth}\vspace{0pt}\centering
\caption{\ablCapEleven}
\label{tab:vavae}\renewcommand{\arraystretch}{1.45}
\setlength{\tabcolsep}{1.5pt}\begin{adjustbox}{max width=\linewidth}
\begin{tabular}{l*{8}{>{\hspace{3.18pt}}c<{\hspace{3.18pt}}}}
\ablBodyEleven
\end{tabular}
\end{adjustbox}
\end{minipage}}\setlength{\ablHeightL}{\dimexpr\ht\ablBoxA+\dp\ablBoxA+\ht\ablBoxC+\dp\ablBoxC+\ht\ablBoxE+\dp\ablBoxE+22pt\relax}\setlength{\ablHeightR}{\dimexpr\ht\ablBoxB+\dp\ablBoxB+\ht\ablBoxD+\dp\ablBoxD+11pt\relax}\ifdim\ablHeightR>\ablHeightL\setlength{\ablHeightL}{\ablHeightR}\fi
\leavevmode\vtop to \ablHeightL{\box\ablBoxA\vskip 11pt plus 1fill\nointerlineskip\box\ablBoxC\vskip 11pt plus 1fill\nointerlineskip\box\ablBoxE\kern0pt}\hfill
\vtop to \ablHeightL{\box\ablBoxB\vskip 11pt plus 1fill\nointerlineskip\box\ablBoxD\kern0pt}
\par
\end{table*}
\fi

\noindent\textbf{Toward the frontier.}
\Cref{tab:roadmap}
traces the path from a reconstruction-only VAE to \method{}, and each core design raises Qwen-Image-Bench
(rows 2a--4 and the SNR and KL gray rows): noisy alignment (row 2a) and supervision that is not shifted towards high noise (row 3) give the two largest steps, whereas clean
alignment following VA-VAE clearly improves editing but adds less to
text-to-image generation. Twelve denoiser blocks give the best Qwen-Image-Bench in the full recipe: 16, 7, or 4 (gray rows
under row 7) cost 0.42, 0.98, or 1.56. Row 8 switches the target to SigLIP2-So400m (with iREPA~\citep{singh2026irepa}), yielding \method{} in \cref{tab:main}.

\noindent\textbf{Noisy vs.\ clean alignment.}
Clean alignment following VA-VAE helps editing over reconstruction only (EditReward 43.0 against
26.2) but not text-to-image generation (Qwen-Image-Bench 21.92 against 22.19), whereas noisy alignment improves both and gives the best Qwen-Image-Bench and editing scores
(\cref{tab:m-align}, top). Removing only the noise ($t=0$, so that our semantic
denoiser reads the clean latent) improves reconstruction (33.86 against 33.12~dB) yet lowers every generation and
editing score, Qwen-Image-Bench from 26.31 to 24.53 and EditReward from 56.3 to 46.9.

\noindent\textbf{Pixel reconstruction from noisy latents.}
RecTok and RoAR-VAE~\citep{shi2025rectok,yue2026roarvaeimprovinglatentdiffusability} both reconstruct pixels from noisy latents.
We test this objective by adding a second decoder and fine-tuning for 80k steps from the 420k checkpoint (\textcolor{citecolor}{Supp.~G.3}). We discard the extra decoder after training.
Compared with the 420k checkpoint, PSNR changes by only
0.02~dB and GenEval rises by 0.7 points, while Qwen-Image-Bench and EditReward fall by 0.68 and 1.5 points
(\cref{tab:m-align}). We hypothesize that this loss redistributes image information across diffusion timesteps
without changing overall latent diffusability.

\noindent\textbf{SNR normalization.}
Without SNR normalization, PSNR and every generation and editing score drop in both settings (\cref{tab:m-align},
bottom; \cref{tab:roadmap}, row 3), as information hacking predicts (\cref{fig:latent-drift}).

\noindent\textbf{Uniform noise sampling.}
Noise samplers that put over 40\% of the samples above $t=0.8$ clearly hurt, while low-noise shifts perform
comparably to uniform sampling (\cref{tab:m-sampling}). Shift
$\sqrt{10}$ is the generator's own training shift.

\noindent\textbf{Caption conditioning.}
Overall, the caption improves most metrics in \cref{tab:m-caption} (26 of 32), including
Qwen-Image-Bench and rFID in all four pairs, both with KL at $C{=}128$ and in \method{} at
$C{=}160$, with the largest Qwen-Image-Bench gain under the high-noise sampler
($+$1.11 against $+$0.59 in the full recipe).

\iflatexml
\else
\Needspace{10\baselineskip}
\fi
\iflatexml
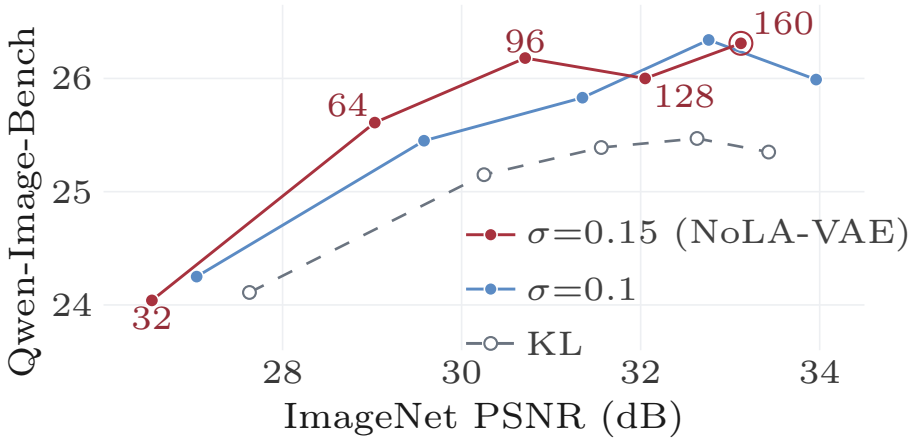
\begin{figure}\centering
\includegraphics[width=0.75\linewidth]{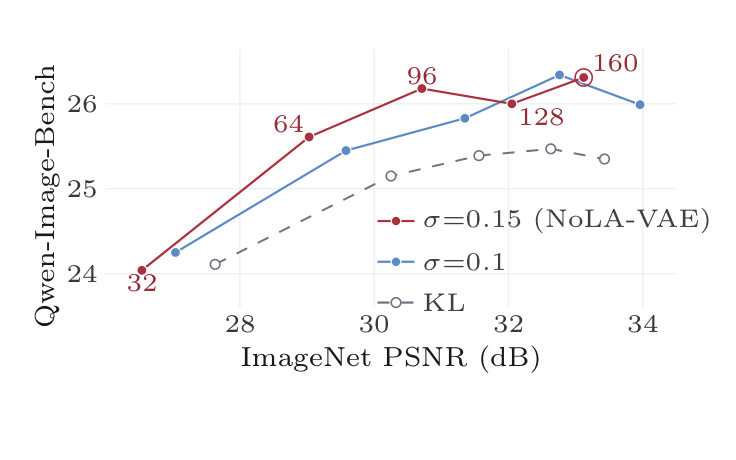}
\else
\begingroup
\setlength{\columnsep}{12pt}
\setlength{\intextsep}{7pt}
\begin{wrapfigure}{r}{0.37\linewidth}
\centering
\begingroup
\definecolor{cPanel}{HTML}{FFFFFF}\definecolor{cGrid}{HTML}{EDEFF2}\definecolor{cOurs}{HTML}{A8323E}\definecolor{cS01}{HTML}{5B8BC4}\definecolor{cKLText}{HTML}{6B7480}\begin{tikzpicture}[
  lab/.style={font=\rmfamily\fontsize{6}{7}\selectfont, inner sep=1pt},
]
\begin{axis}[
  scale only axis, width=0.82\linewidth, height=65pt,
  xmin=26.0, xmax=34.5, ymin=23.6, ymax=26.65,
  axis background/.style={fill=cPanel},
  axis line style={draw=none}, tick style={draw=none},
  grid style={cGrid, line width=0.3pt}, grid=major,
  tick label style={font=\rmfamily\fontsize{6.4}{7.4}\selectfont, text=black!78},
  label style={font=\rmfamily\fontsize{6.9}{7.9}\selectfont, text=black!90},
  xtick={28,30,32,34}, ytick={24,25,26},
  xticklabel style={yshift=1.5pt}, yticklabel style={xshift=1.5pt},
  xlabel={ImageNet PSNR (dB)}, xlabel style={yshift=3.5pt},
  ylabel={Qwen-Image-Bench}, ylabel style={yshift=-5pt, xshift=-4.5pt},
  clip=false,
]
\addplot[cKLText, dashed, line width=0.5pt, mark=*, mark size=1.2pt, mark options={solid, fill=white, draw=cKLText, line width=0.4pt}] coordinates {(27.63,24.11) (30.25,25.15) (31.56,25.39) (32.63,25.47) (33.43,25.35)};
\addplot[cS01, line width=0.55pt, mark=*, mark size=1.25pt, mark options={draw=white, line width=0.3pt}] coordinates {(27.04,24.25) (29.58,25.45) (31.35,25.83) (32.76,26.34) (33.96,25.99)};
\addplot[cOurs, line width=0.55pt, mark=*, mark size=1.25pt, mark options={draw=white, line width=0.3pt}] coordinates {(26.54,24.04) (29.03,25.61) (30.71,26.18) (32.05,26.00) (33.12,26.31)};
\draw[cOurs, line width=0.4pt] (axis cs:33.12,26.31) circle[radius=2.15pt];
\node[lab, text=cOurs!88!black, anchor=north] at (axis cs:26.54,24.04) {32};
\node[lab, text=cOurs!88!black, anchor=south east] at (axis cs:29.03,25.61) {64};
\node[lab, text=cOurs!88!black, anchor=south] at (axis cs:30.71,26.18) {96};
\node[lab, text=cOurs!88!black, anchor=north west, xshift=0.3pt] at (axis cs:32.05,26.00) {128};
\node[lab, text=cOurs!88!black, anchor=south west, xshift=0.9pt, yshift=0.5pt] at (axis cs:33.12,26.31) {160};
\draw[cOurs, solid, line width=0.55pt] (axis cs:30.05,24.62) -- (axis cs:30.60,24.62);
\path[fill=cOurs, draw=white, line width=0.3pt] (axis cs:30.325,24.62) circle[radius=1.2pt];
\node[lab, text=black!75, anchor=west] at (axis cs:30.65,24.62) {$\sigma{=}0.15$ (\method{})};
\draw[cS01, solid, line width=0.55pt] (axis cs:30.05,24.14) -- (axis cs:30.60,24.14);
\path[fill=cS01, draw=white, line width=0.3pt] (axis cs:30.325,24.14) circle[radius=1.2pt];
\node[lab, text=black!75, anchor=west] at (axis cs:30.65,24.14) {$\sigma{=}0.1$};
\draw[cKLText, dashed, line width=0.55pt] (axis cs:30.05,23.66) -- (axis cs:30.60,23.66);
\path[fill=white, draw=cKLText, line width=0.4pt] (axis cs:30.325,23.66) circle[radius=1.2pt];
\node[lab, text=black!75, anchor=west] at (axis cs:30.65,23.66) {KL};
\end{axis}
\end{tikzpicture}
\endgroup
\fi
\caption{\textbf{Equal capacity lies above KL at medium and high channel counts.}}
\label{fig:channels}
\iflatexml
\end{figure}
\else
\end{wrapfigure}
\fi
\noindent\textbf{Equal-capacity \mbox{constraint.}}
Clipping helps and fixed noise helps more (\cref{tab:m-constraint}), overtaking KL
(\cref{tab:roadmap}, row 4; \cref{fig:channels}): equal capacity per channel removes channel imbalance, and its gain
over KL emerges as the channel count increases: absent at 32 channels, it becomes clear at medium and high channel
counts (up to 0.96 Qwen-Image-Bench at 160).

\iflatexml
\noindent\textbf{Target choice.}
\else
\phantomsection\label{sec:abl-teacher}\noindent\textbf{Target choice.}
\fi
Swapping the target (\cref{tab:teacher}) changes text rendering most
(\cref{sec:targets}); PSNR stays within 32.83--33.47~dB and Qwen-Image-Bench within 25.71--26.37, with
SigLIP2-So400m, our main target, highest on QIB and editing.
\iflatexml
\par
\else
\par\endgroup
\fi

\iflatexml
\else
\Needspace{5\baselineskip}
\fi
\noindent For video (\cref{tab:teacher}, bottom), aligning images to DINOv2 already improves every generation benchmark
over the reconstruction-only VAE, and also aligning every latent frame to the DiT teacher improves them further.
Only adding the DiT teacher clearly raises generated motion (dynamic degree
60.3 against 50.8 and 48.9; \cref{fig:motion-probes}a). The reconstruction-only VAE reconstructs best yet generates worst.
\par

\iflatexml
\else
\Needspace{5\baselineskip}
\fi
\noindent\textbf{Comparison with REPA-E.}
With the same architecture,
\method{} beats VA-VAE~\citep{yao2025vavae} and REPA-E's e2e
VA-VAE on every generation and editing metric
(Qwen-Image-Bench 25.08 against 23.11 and 22.90; \cref{tab:vavae}): it clearly outperforms REPA-E, and VAE training is simple and elegant, since it needs
only a small temporary denoiser rather than end-to-end training with a diffusion transformer.

\noindent\textbf{Encoder backbone.}
With the same LDM decoder, replacing the convolutional encoder with a randomly initialized ViT
barely changes PSNR but nearly doubles rFID (0.215 to 0.412) and costs 10.2 EditReward points (\textcolor{citecolor}{Tab.~S14}).
With DINOv3-B weights and two-stage training as in PS-VAE~\citep{zhang2025psvae}, the ViT leads on editing but loses 2.4~dB in PSNR
and 2.29 QIB points. In our visual comparisons, we also observe occasional texture artifacts with the ViT encoder.
We leave it to future work to determine their cause.

\section{Conclusion}
\label{sec:conclusion}

We push the reconstruction--diffusability frontier of VAEs. Within the noisy semantic learning framework, we
resolve four obstacles and unlock its full potential. We further establish a principle for choosing and combining
representation targets, a low-cost way to improve chosen aspects of diffusability (e.g., text, motion, faces, or hands), and verify that it is highly
effective. \method{} reaches state-of-the-art performance on images and videos against
community-released VAEs, and the approach generalizes naturally to other modalities such as speech.

\iflatexml
\else
\clearpage
\pdfbookmark[0]{References}{references}
\renewcommand{\bibfont}{\fontsize{8.55}{10.15}\selectfont\ifXeTeX\spaceskip=.32em plus .17em minus .14em\fi\interlinepenalty=10000\relax}
\setlength{\bibsep}{0.75pt plus .4pt}
\renewcommand{\bibnumfmt}[1]{\textcolor{paperblue}{\small\textsf{[#1]}}}
\newcommand{\citedpage}[1]{\hyperlink{page.#1}{#1}}
\fi

\end{document}